\documentclass[10pt,twocolumn,letterpaper]{article}

\usepackage[pagenumbers]{cvpr} 

\definecolor{cvprblue}{rgb}{0.21,0.49,0.74}
\usepackage[pagebackref,breaklinks,colorlinks,allcolors=cvprblue]{hyperref}

\def\confName{CVPR}
\def\confYear{2027}

\title{\textbf{RubricShift}: How Observing Outputs Changes Visual Generation Evaluation}

\author{
Shweta Bhardwaj$^{1,2}$\thanks{This work was conducted during an internship at Deccan AI.} \quad
Ankit Khedia$^{2}$ \quad
Shikha Kumari$^{2}$ \quad
Syed Shakeel Imdad$^{2}$ \\[4pt]
Navaneeth Bodla$^{2}$ \quad
Tianyi Zhou$^{3}$ \\[6pt]
$^{1}$University of Maryland, College Park \quad
$^{2}$Deccan AI \\[2pt]
$^{3}$Mohamed bin Zayed University of Artificial Intelligence (MBZUAI) \\[4pt]
{\tt\small shweta12@umd.edu} (corresponding author)
}

\begin{document}
\maketitle
\begin{abstract}

Generation instructions describe what an image or video should depict, but often leave implicit how faithfully, consistently, or plausibly that content should be rendered. Rubrics constructed from instructions and source media may therefore overlook important visual failures, even when every specified criterion is correctly evaluated. Inspecting generated outputs can reveal missing requirements, but may also introduce criteria tailored to the observed generations. We introduce \textbf{RubricShift}, a paired human study examining how output exposure changes evaluation requirements and whether the discovered criteria improve visual generation evaluation. Across 259 tasks spanning five image and video generation settings, annotators first construct output-blind rubrics and then add criteria after inspecting outputs from three generators, yielding 860 additions and 23,034 criterion--output judgments. We identify a substantial \emph{specification--discovery gap}: 69\% of additions check previously unspecified properties, and 80.6\% of their detected failures are unmatched by corresponding output-blind failures. These additions change the top-scoring output set in 20\% of tasks, primarily by resolving ties. 
Among pairs tied by output-blind rubrics but separated by the additions, agreement with independent human preferences reaches 67.2\%, compared with 50\% for random tie-breaking.
Expanded criteria also improve automated screening of visual failures, particularly in source fidelity and temporal stability. Our findings demonstrate that observing generated outputs can uncover consequential evaluation requirements and help resolve ambiguities that input-derived rubrics leave unaddressed.

\end{abstract}    

\section{Introduction}
\label{sec:intro}

A generated image may depict the objects requested by its prompt yet fail to preserve their attributes, counts, or spatial relationships \cite{TIFA, DSG}. A generated video may depict the intended action while exhibiting inconsistent subject appearances, unnatural motion, or temporal artifacts \cite{VBench, EvalCrafter}. Such failures highlight a gap between the requirements explicitly stated in a generation instruction and those needed to assess the resulting output. Evaluation must account for visual fidelity, consistency, and plausibility, including properties that may remain implicit in the instruction.

Rubric-based evaluation represents these requirements as explicit, checkable criteria. Fine-grained visual evaluations derive verifiable questions from generation instructions \cite{TIFA, VPEval, DSG}. Recent methods construct sample-specific rubrics: VideoArgus generates criteria from each video-generation input and applies them across candidate outputs \cite{VideoArgus}, while RubricRM learns input-conditioned rubric generation and scoring for image generation and editing \cite{RubricRM}. Sample-specific rubrics are also used to provide fine-grained feedback for generative-model optimization \cite{RubricRL, RewardVerse, ban2026rubricreward}, extending the relevance of rubric coverage beyond evaluation. These approaches depend on the requirements represented in the rubric. An omitted requirement may leave a visual failure unaccounted for even when individual criteria are evaluated accurately, raising concerns about evaluation coverage and construct validity \cite{Ross2024}. Constructing rubrics from the instruction and source media before observing generations provides a common evaluation specification across candidates, but requires anticipating relevant visual failures from the input alone.

Prior studies of LLM-output evaluation examine how evaluation criteria evolve after exposure to model responses \cite{Shankar2024, Szymanski2026}. RubricCraft constructs and repairs rubrics using sampled agent solutions \cite{RubricCraft}. In visual generation, AutoRubric-T2I derives evaluation rules from generated image preference pairs \cite{AutoRubricT2I}. These studies establish the use of generated outputs for constructing or refining evaluation criteria. The effect of output exposure on the evaluation specification remains less well characterized in image and video generation. In particular, existing studies do not establish how the same rubric writer's requirements change after inspecting visual outputs, whether the additions identify previously omitted and consequential failures, or how they affect evaluation decisions. Their applicability across generators and utility for independent human-preference evaluation and automated verification also warrant systematic assessment.

We introduce \textbf{RubricShift}, a systematic study of how observing generated images and videos changes the requirements specified in sample-specific evaluation rubrics. Using a paired human protocol across 259 tasks spanning text-to-image, image-to-image, text-to-video, image-to-video, and video-to-video generation, we compare criteria written before and after output exposure. The same annotator first constructs an output-blind (OB) rubric from the instruction and source media, then inspects outputs from three generators and adds output-informed (OI) criteria while preserving the original rubric. Separate annotators rate every criterion against every output. The corpus contains 6,818 OB criteria, 860 OI additions, and 23,034 criterion--output judgments. We examine the novelty, consequence, and evaluation effects of these additions, compare their coverage against strong output-blind LLM rubric writers, and assess their transfer across observed generators. We further investigate their utility for human-preference alignment and automated failure screening.

Our results establish a \textbf{specification--discovery gap in visual generation evaluation}. Output exposure shifts criterion coverage toward temporal stability, motion and physics, and source fidelity. Independent assessments classify 69\% of OI additions as checking previously unspecified properties, while 80.6\% of their detected failures are unmatched by corresponding OB failures. Human raters judge 95\% of sampled additions to describe noticeable or unacceptable violations. OI criteria distinguish generations more frequently than OB criteria (67\% versus 27\%) and change the top-scoring output set in 51 of 259 tasks, primarily by resolving ties. Two strong output-blind LLM writers explicitly cover only 44--45\% of human-discovered requirements under matched criterion budgets. The discovered criteria also detect failures across observed generators at rates comparable to dimension-matched OB checks.

We find that \textbf{discovered requirements can improve human-preference alignment and automated failure screening when applied selectively}. Among pairs tied by OB criteria and separated by OI additions, the expanded rubric selects the human-preferred output in 67.2\% of cases. Consulting OI criteria selectively to resolve OB ties increases preference agreement from 67.3\% to 70.7\% in the studied sample. A held-out experiment on new generations using AI-rated criteria provides preliminary evidence of similar tie-breaking behavior. Expanded rubrics also improve automated failure screening in several evaluation dimensions, including source fidelity (balanced accuracy 0.62 to 0.69) and temporal stability (0.58 to 0.64). Automated winner agreement with human rubric ratings remains limited. These findings support using output-discovered requirements to resolve ambiguous evaluation decisions and improve dimension-specific failure screening.

\noindent

\section{Our Study Design}
\label{sec:design}

\begin{figure*}[t]
    \centering
    \includegraphics[
    width=0.95\textwidth,
        trim={1cm 1.25cm 1cm 1cm}, 
        clip,
        keepaspectratio
    ]{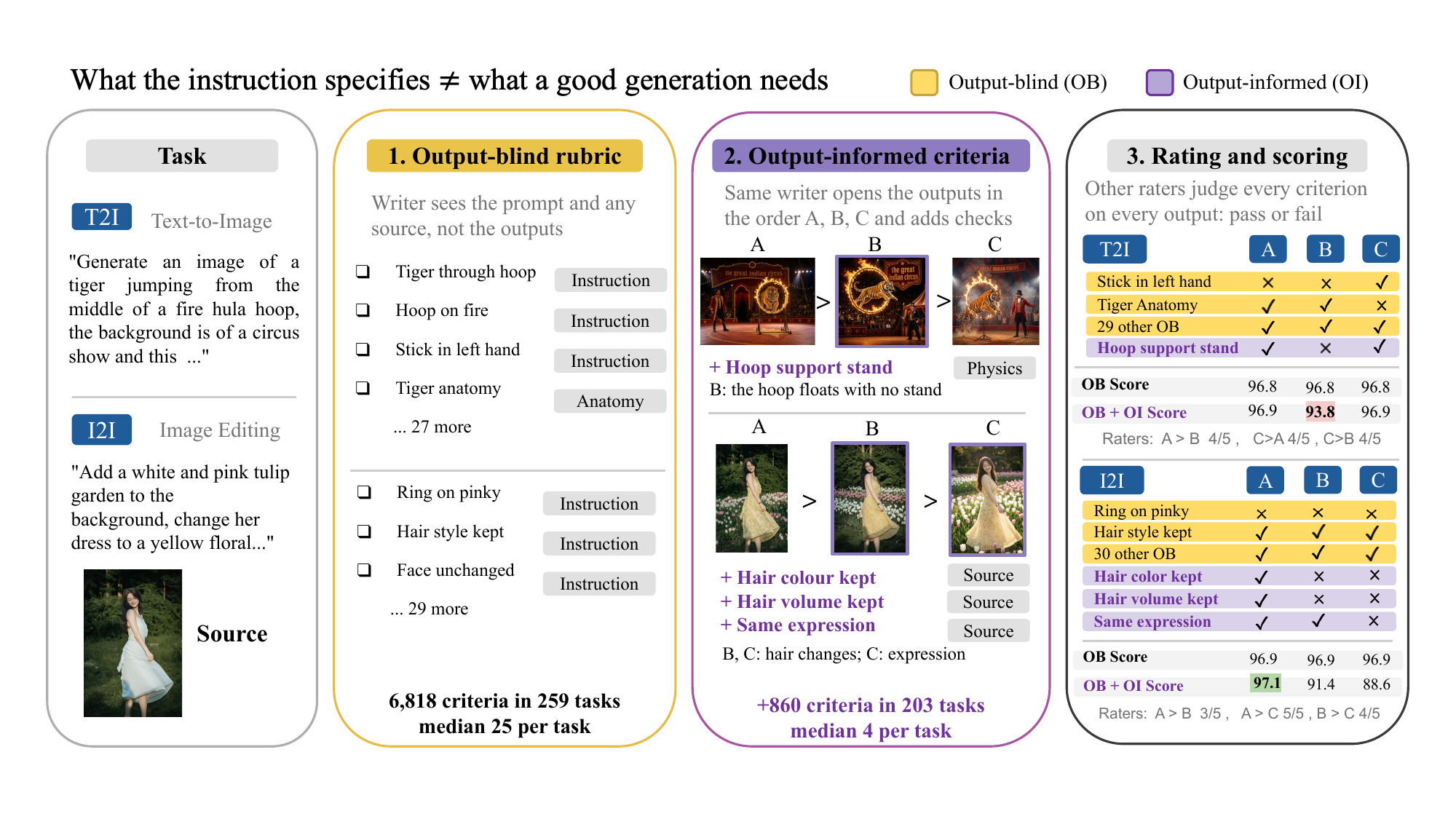}
\caption{\small \textbf{Overview of RubricShift's design,} shown on one text-to-image task (top) and one image-editing task (bottom). (1) An annotator writes the output-blind (OB) rubric from the prompt and, for editing, the source image alone. (2) The same annotator opens the three outputs as tabs in the order A, B, C and adds output-informed (OI) criteria while viewing them. (3) Separate raters mark every criterion pass or fail on every output; a task's score is the weighted share of criteria passed. In both tasks the OB rubric ties all three outputs. The added checks either push one output to the bottom (top: B's floating hoop, red) or pick a single winner (bottom: A, violet). These outcomes agree with
independent rubric-blind preferences collected from
five raters per pair for these illustrative examples.}
    \label{fig:overview}
\end{figure*}

\paragraph{Design and corpus.}
RubricShift measures how evaluation requirements change
after a rubric writer observes generated outputs (Fig.~\ref{fig:overview}). Rubrics are task-specific because the requirements left implicit depend on the prompt and source media. The same annotator constructs both the output-blind and output-informed rubrics, allowing us to examine changes associated with output exposure while controlling for differences between writers.
We use human annotators so that the effect of output exposure is not confounded with an LLM's ability to anticipate failures, or with blind spots an LLM writer may share with the generators and the AI judges. Whether LLM rubric writers can anticipate, without seeing any output, the criteria that annotators add after viewing is tested separately (Sec.~\ref{sec:rq3}).
The corpus has 259 English tasks in five settings (App. Table~\ref{tab:study_design}): text-to-image (56), image-to-image editing (50), text-to-video (52), image-to-video (50) and video-to-video editing (51), spanning how requested content is rendered, what must be preserved from a source, and motion, temporal stability and sound. Each task has three outputs, A, B and C, from three providers' generators, nine in all: GPT-Image-2~\cite{gptimage2}, ChatGPT-Image~\cite{chatgptimage}, MAI-Image-2.5-Pro~\cite{MAIImage25Pro}, Gemini~3~Pro~Image~\cite{gemini3proimage}, Gemini~Omni~Flash~\cite{geminiomniflash}, Grok~Imagine~Image and Grok~Imagine~Video~\cite{grokimagine}, Grok~Imagine~Video~1.5~\cite{grokimaginevideo15} and HappyHorse~1.1~\cite{happyhorse11} (identifiers in App.~\ref{app:generators}). A letter names the same generator within a setting but not across settings, so generators are compared only within a setting.

\paragraph{Protocol.}
An annotator first writes the output-blind (OB) rubric from the prompt and any source image or video: single statements that an output either meets or does not (``The image contains a young man.''), each with a weight (89\% weight 10, the rest 5 or 3) and a category tag, 6,818 in all and a median of 25 per task. The same annotator then opens the outputs as tabs in the fixed order A, B, C, which can only be opened in that order, and adds output-informed (OI) criteria while viewing them, leaving the OB rubric unchanged; the additions form one list per task, applied to all three outputs, and number 860 in 203 tasks (median 4). Annotators other than the writer then mark every criterion, output-blind and output-informed, as met or not met on each of the three outputs, once per criterion and output: (6{,}818 + 860) criteria $\times$ 3 outputs = 23{,}034 judgments. The rating sheet lists the OB and OI criteria separately, so the raters could tell which criteria were added, which the AI judges of Sec.~\ref{sec:verification_gap} cannot.

\begin{figure*}[ht]
    \centering
    \includegraphics[
    width=0.93\textwidth,
        trim={0.09cm 0.09cm 0.1cm 0.1cm}, 
        clip,
        keepaspectratio
    ]{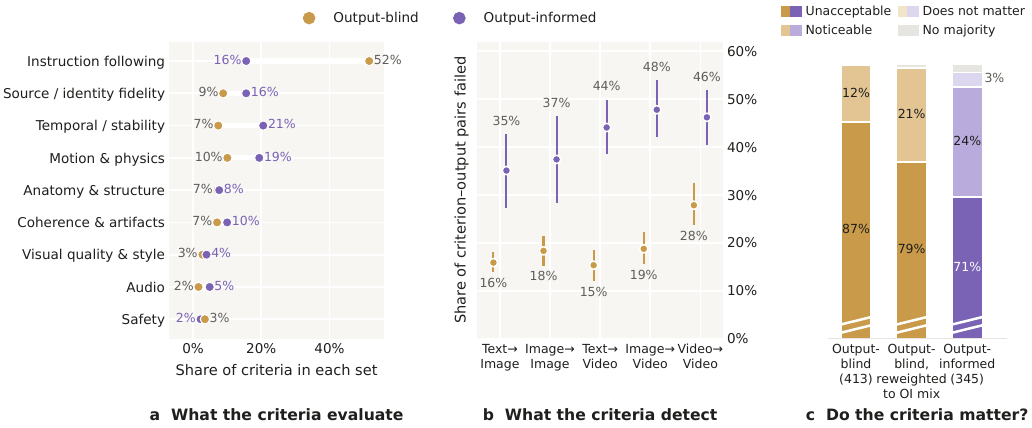}
    \caption{\small \textbf{RQ1: Criterion coverage, failure detection, and consequence.}
(a) Distribution of OB (6,818) and OI (860) criteria across nine evaluation dimensions. (b) Share of criterion--output judgments marked as failures, by generation setting. (c) Independent human judgments of how much an isolated criterion violation would matter (413 OB and 345 OI criteria across 100 tasks); OB is also reweighted to match the OI dimension distribution. OI criteria were written after viewing outputs, so higher failure rates partly reflect targeted discovery. Intervals are 95\% task-bootstrap CIs.
}
    \label{fig:evaluate_detect_and_consequence}
\end{figure*}

\paragraph{Scoring and analysis.}
An output's score is the weighted share of criteria it meets, from the OB criteria alone or from all criteria (OB+OI), and a task's decision is its top-scoring set, with exact ties kept; a criterion separates, or discriminates among, a task's outputs when one or two of them fail it. The writers' 51 category tags are grouped into nine evaluation dimensions (see Fig~\ref{fig:evaluate_detect_and_consequence}(a); mapping in App.~\ref{app:dimensions}), and the measurements added for each question (novelty and consequence assessments, LLM rubric writers, rubric-blind human preferences and AI verification) are described with its results. Unless noted, brackets give 95\% intervals from 2{,}000 bootstrap resamples of tasks within each setting.
\section{Results: The Specification–Discovery Gap}
\label{sec:results}

\begin{figure}[t]
    \centering
    \includegraphics[width=\linewidth]{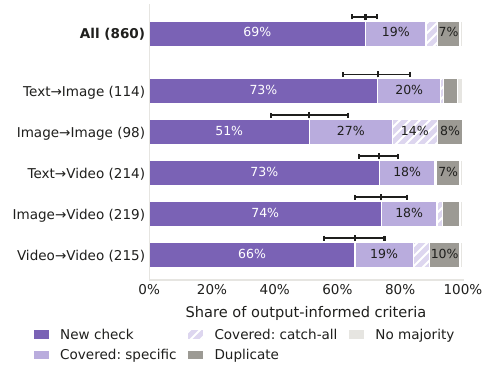}

\caption{\small \textbf{RQ1: Novelty of output-informed criteria.}
Three LLM judges compare each OI criterion (860 across 203 tasks) with its task's OB rubric, without viewing the  outputs. Counts indicate criteria per setting; whiskers show 95\% task-bootstrap CIs for the novel share.}

    \label{fig:novelty}
\end{figure}

\subsection{RQ1: Which checks do output-blind rubrics miss, and do the missing checks matter?}
\label{sec:rq1}


\textbf{Output exposure shifts evaluation beyond requested content.}
Instruction following accounts for 51.7\% of OB criteria but only 15.6\% of OI additions, while temporal stability increases from 7.4\% to 20.6\%, motion and physics from 10.1\% to 19.4\%, and source/identity fidelity from 8.8\% to 15.6\% (Fig.~\ref{fig:evaluate_detect_and_consequence}a). The additions thus emphasize how generated content behaves, persists, and preserves its source, rather than primarily whether requested elements appear.

\textbf{The additions reveal new requirements and previously undetected failures.}
Three LLM judges (GPT-5.6\footnote{\url{https://developers.openai.com/api/docs/models/gpt-5.6-sol}}, Gemini 3.1 Pro \footnote{\url{https://deepmind.google/models/gemini/}} and Qwen 3.8 Max \footnote{\url{https://qwen.ai/blog?id=qwen3.8)}}, compared each OI criterion against the entire OB rubric (Fig.~\ref{fig:novelty}). By majority vote, 69.0\% [64.7, 72.7] check previously unspecified properties, 22.9\% refine broader OB checks, and only 7.2\% duplicate existing ones. This finding is consistent across judges (63--71\% individually; pairwise Cohen's $\kappa=0.65$--$0.70$). Novelty also translates into failure detection: of the 1,125 failures recorded by OI criteria, 80.6\% [76.9, 84.1] are unmatched by failures of corresponding OB checks on the same output. Even when any OB failure in the same evaluation dimension counts as a match, 56.2\% [50.3, 61.9] of OI failures occur where the OB rubric passed that dimension. Thus, the additions expose not only omitted specifications but also failures that existing checks do not flag.

\textbf{The discovered requirements are clear and consequential.}
Independent raters confirm that 80.3\% [76.5, 84.0] of OI criteria fail at least one observed output, with 44\% of OI criterion--output judgments marked as failures versus 19\% for OB (Fig.~\ref{fig:evaluate_detect_and_consequence}b). Because OI criteria were written after observing generations, this difference reflects targeted failure discovery rather than intrinsically greater sensitivity. To assess consequence independently, we ran a meta-evaluation on 100 tasks (20 per setting) in two rounds of 50, covering 758 criteria: 345 OI criteria and 413 OB criteria matched to their failure profile. Three annotators per round, who had not worked on the task and were not told which criteria were OI, judged each criterion. Nearly all were judged clear (98.3\% OI; 99.5\% OB). For 95.1\% of OI criteria, a violation in isolation was judged either unacceptable (71.0\%) or a noticeable degradation (24.1\%); the corresponding OB share was 99.8\% (87.4\% unacceptable; Fig.~\ref{fig:evaluate_detect_and_consequence}c). About half of the gap in the unacceptable share reflects the dimensions the additions cover: reweighting OB criteria to the OI dimension mix shrinks it from $-16.4$ points [$-21.7$, $-11.4$] to $-7.6$ [$-14.2$, $-0.3$], and the share that matters at all differs by $-4.1$ [$-7.3$, $-1.1$]. In 76\% [68, 84] of tasks, at least one addition is both new and judged unacceptable. The additions therefore capture meaningful requirements, although they are somewhat less often judged unacceptable than comparable OB checks.

\subsection{RQ2: Do these rubric additions improve discrimination and evaluation decisions?}
\label{sec:rq2}

\begin{figure}[ht]
    \centering
    \includegraphics[width=\linewidth]{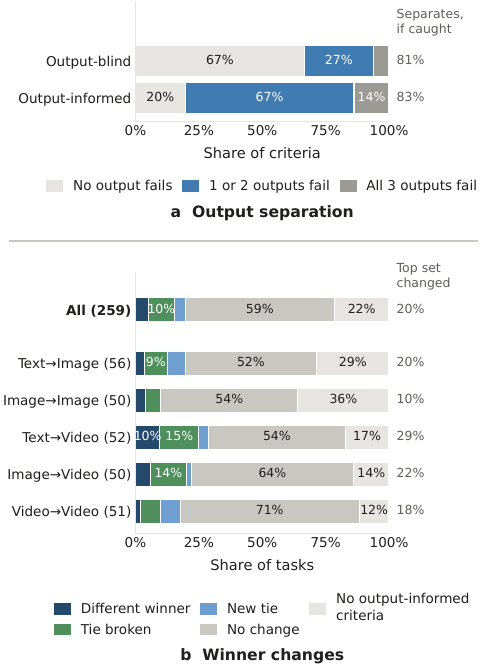}

\caption{\small \textbf{RQ2: Output separation and winner changes.}
(a) \textit{Output separation:} Share of OB and OI criteria failed by zero, one or two, or all three outputs. One or two failures indicate separation; the right column shows separation conditional on failure.
(b) \textit{Winner changes:} How adding OI criteria changes each task's top-scoring output set, including ties. The right column shows the share of tasks with a changed top-scoring set.}

    \label{fig:discrimination_and_decisions}
\end{figure}

\textbf{Discovered criteria distinguish more outputs by detecting more failures.}
A criterion discriminates among a task's three generations when one or two fail it. This holds for 67\% of OI criteria versus 27\% of OB criteria (Fig.~\ref{fig:discrimination_and_decisions}a). The difference is driven primarily by failure detection: 80\% of OI criteria identify at least one failure, compared with 33\% of OB criteria. Conditional on detecting a failure, both discriminate at similar rates (83\% versus 81\%); only 14\% of OI criteria fail all three outputs. Thus, OI additions more often distinguish the observed generations because they target failures, not because they are inherently more discriminative.

\textbf{The additions primarily resolve ambiguous decisions.}
Adding OI criteria changes the top-scoring output set in 51 of 259 tasks (20\% [15, 25]), or 25\% of tasks with additions (Fig.~\ref{fig:discrimination_and_decisions}b). Most changes resolve an OB tie (27 tasks), while 13 alter the winning output or tied set and 11 introduce a new tie. Among the 50 tasks tied at the top under OB, 60\% change their top set. At the pair level, OI additions separate 64\% of previously tied pairs but reverse only 4\% of previously ordered pairs. Aggregate model rankings remain largely stable (App.~\ref{app:rq2-decisions}). Hence, the main evaluation effect is finer discrimination among generations that OB rubrics treat as equivalent, rather than broad model reranking. Whether these decisions better reflect human preference or can be reproduced by automated judges is examined in RQ5.

\subsection{RQ3: Could the additions have been anticipated by LLMs?}
\label{sec:rq3}

\begin{figure*}[t]
    \centering
    \includegraphics[
        width=\textwidth,
        keepaspectratio
    ]{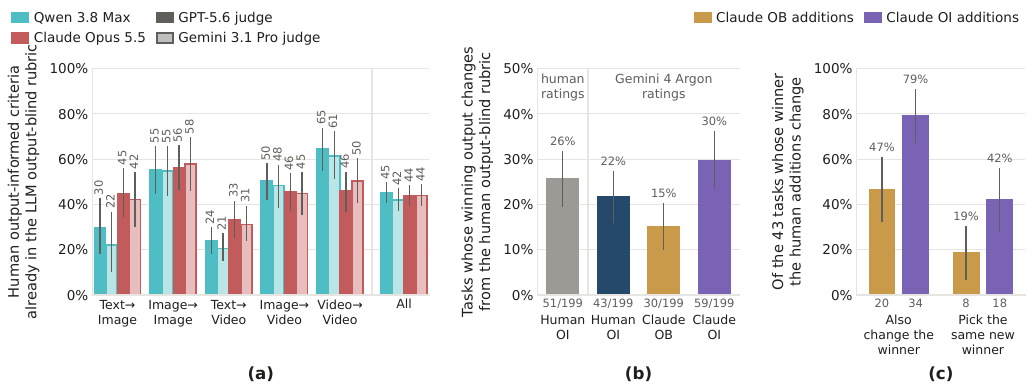}
\caption{\small \textbf{RQ3: LLM anticipation and rubric expansion.}
(a) Share of human OI criteria covered by OB rubrics from Qwen 3.8 Max (teal) and Claude Opus 5.5 (red), assessed by GPT-5.6 (dark) and Gemini 3.1 Pro (light). 
(b) Share of tasks whose top-scoring output set changes after expanding the human OB rubric with human OI, Claude OB, or Claude OI criteria under matched budgets; human OI is evaluated with both human and Gemini 4 Argon ratings, while Claude additions use Gemini ratings.
(c) Among 43 tasks changed by Gemini-rated human OI criteria, the share also changed by Claude's additions and the share selecting the same new top set.
Results cover the 199 of 203 tasks with OI additions for which Qwen produced an output-blind rubric; error bars show 95\% bootstrap CIs.}
    \label{fig:llm_anticipation_and_decisions}
\end{figure*}

\textbf{Strong LLMs fail to anticipate most output-discovered requirements, even with matched criterion budgets.}
We compare output-blind rubrics written by Qwen 3.8 Max and Claude Opus 5.5\footnote{\url{https://www.anthropic.com/claude-opus-5-5}}, with Claude asked for exactly as many criteria per task as Qwen wrote (median 23; Fig.~\ref{fig:llm_anticipation_and_decisions}a). Across the 199 tasks with OI additions for which Qwen produced an output-blind rubric (850 of the 860 additions), the two rubrics explicitly cover only 45\% and 44\% of human OI criteria, respectively (GPT-5.6 judge; 42\% and 44\% with Gemini 3.1 Pro). Coverage remains similarly low for criteria violated by at least one output (44\% for both; 40\% and 43\% with Gemini). Qwen performs worst on text-only tasks (21--30\% coverage), where Claude does better (31--45\%), but Claude performs worse on source-conditioned tasks. In contrast, Qwen covers 81\% (84\% with Gemini) of human OB criteria, indicating that the gap is concentrated in requirements discovered through output inspection.

Giving LLMs access to outputs provides only modest gains in coverage: Qwen's OI revision improves by 3--4 points, while Claude, instructed to add as many criteria as humans after viewing the same outputs in the same order, reaches 50--53\%. We further test whether simply expanding the human OB rubric with matched numbers of LLM-written criteria can reproduce the evaluation effects of human OI additions. With Gemini-4 Argon judge\footnote{\url{https://deepmind.google/models/model-cards/gemini-4-argon/}} rating all added criteria, blind expansion changes the top-ranked output in 15\% of tasks, compared with 22\% for human OI additions and 30\% for Claude OI additions (Fig.~\ref{fig:llm_anticipation_and_decisions}b). Among the 43 tasks whose top output changes under human OI criteria, blind expansion recovers the same new selection in only 8 tasks, compared with 18 for Claude OI (Fig.~\ref{fig:llm_anticipation_and_decisions}c). Thus, stronger blind writers anticipate less than half of human-discovered requirements, and adding more blind criteria does not reproduce their downstream evaluation effects.

\subsection{RQ4: Do discovered requirements generalize and bias evaluation?}
\label{sec:rq4}

\begin{figure}[ht]
    \centering
    \includegraphics[width=0.8\linewidth]{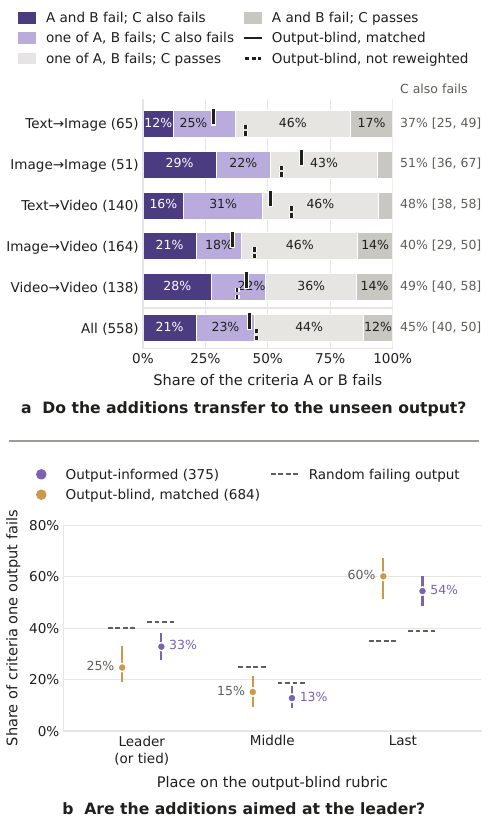}
\caption{\small \textbf{RQ4: Cross-generator failure detection and bias.}
(a) Among OI criteria failed by A or B, bars show whether C also fails; solid and dashed ticks indicate dimension-matched and unmatched OB references. 
(b) For criteria failed by exactly one output, bars show its OB rank (first, middle, last), comparing OI (violet) with matched OB (yellow); dashed lines show random-allocation expectations accounting for ties.
Error bars: 95\% bootstrap CIs.}
    \label{fig:transfer_and_bias}
\end{figure}

\textbf{Discovered requirements show cross-generator transfer.}
Criteria written after viewing particular generations may capture failures specific to those outputs. Our annotation platform presents outputs sequentially (A, B, C), with annotators writing criteria while inspecting each output before proceeding to the next. To examine transfer to C, we select OI criteria failed by A or B and test whether C also fails them. As a reference, we select OB criteria failed by A or B in the same tasks and reweight them to match the OI distribution across nine evaluation dimensions within each setting (\emph{matched blind reference}; App.~\ref{app:rq4-extra}).

C fails 44.8\% [39.6, 50.0] of the 558 selected OI criteria, comparable to 42.8\% [37.0, 48.1] for the matched blind reference (difference +2.0 points [-4.7, 9.2]; Fig.~\ref{fig:transfer_and_bias}a). Transfer is higher when both A and B fail a criterion than when only one does (64.7\% vs.\ 35.0\% for OI; 64.1\% vs.\ 35.5\% for OB), indicating a similar pattern for both criterion sets. Viewed from C, the selected OI criteria cover 65.3\% [59.5, 70.3] of its OI-detected failures, compared with 9.1\% explicitly covered by the original OB rubric (32.6\% including broader checks). Thus, requirements associated with failures in A or B also detect substantial failures in C, at rates comparable to matched OB checks. However, the remaining third of C's OI-detected failures are not captured by this selection, and the failure-based criterion selection does not itself establish when each criterion was written.

\textbf{Exposure-related bias remains unresolved.}
Among OI criteria failed by exactly one output, 33\% [28, 38] penalize the OB leader, compared with 42\% expected under random allocation, while 54\% penalize the lowest-ranked output versus 39\% expected (Fig.~\ref{fig:transfer_and_bias}b). Dimension-matched OB criteria show a similar pattern, with 25\% penalizing the leader and 60\% the lowest-ranked output. Relative to this reference, OI additions shift failures toward the leader by 8 percentage points, although the difference is uncertain [-0.4, 14.9]. Moreover, 40 of the 51 changed task-level decisions involve an addition uniquely failed by an OB leader. While we find no clear systematic penalties by viewing order or generator (App.~\ref{app:rq4-extra}), these results cannot distinguish differential scrutiny of leading outputs from the discovery of genuine failures that the OB rubric missed.

\section{RQ5: When Do Discovered Criteria Help Evaluation?}
\label{sec:rq5}
Discovering a meaningful criterion/requirement does not guarantee that it determines
which output viewers prefer or that an automated judge can verify it reliably.
We examine these distinct consequences using rubric-blind human preferences
and AI-based criterion verification.

\subsection{Holistic preference: consequential checks need not dominate choice}
\label{sec:preference_gap}

We collected independent, rubric-blind preferences for all three output pairs
of each of 100 selected tasks (300 pairs; three annotators per pair). The
sample intentionally includes 75 tasks in which the output-blind (OB) and
expanded (OB+OI) rubrics disagree on at least one pair and 25 control tasks;
thus, agreement rates characterize this disagreement-enriched sample rather
than all 259 tasks (App.~\ref{app:rq5-extra}).

\begin{figure}[t]
    \centering
    \includegraphics[width=0.85\linewidth, height=0.65\linewidth]{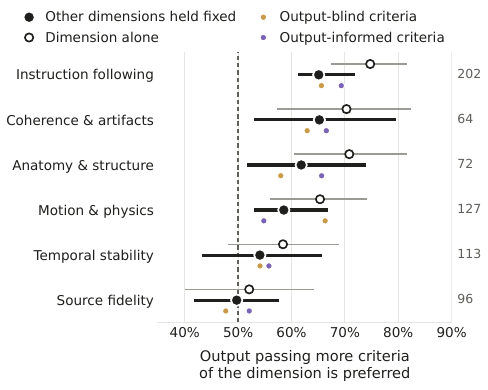}

\caption{\small \textbf{RQ5: Human preference by rubric dimension.} Filled dots show fitted preference probabilities for one additional passed criterion, holding other dimensions fixed; open circles show unadjusted rates. Small yellow and violet dots distinguish OB and OI estimates. Numbers indicate pairs differing by dimension (300 total); dashed line marks 50\%. Preferences use majority votes from three rubric-blind raters; error bars show 95\% bootstrap CIs.
}
    \label{fig:rq5_weights}
\end{figure}

\textbf{Preference emphasizes dimensions rather than rubric origin.}
We regress the majority preference on pairwise differences in passed criteria,
separated by evaluation dimension and criterion origin. Pooling origins, an
additional passed instruction-following criterion is associated with a 65\%
[61,72] probability of preferring that output, compared with 54\% [43,66] for
temporal stability and 50\% [42,58] for source fidelity, holding other
measured dimensions fixed (Fig.~\ref{fig:rq5_weights}). The
corresponding estimates for OB and OI criteria overlap within dimensions.
These associations describe which observed differences accompany holistic
choices; they do not identify causal weights or show that viewers failed to
notice particular defects.

\textbf{Consequences in isolation do not imply preference dominance.}
The independent consequence study in Sec.~\ref{sec:rq1} judged 49 of 64
sampled OI source-fidelity and temporal-stability criteria (77\%) unacceptable
to violate in isolation. Yet, among 98 criterion--pair cases in which these
unacceptable criteria separate preference candidates, the preferred output
passes the criterion in only 42 (43\%) (App. table \ref{tab:rq5-severity}). These have different denominators
(criteria versus criterion--pair cases), but jointly demonstrate a tension:
\textit{a failure judged consequential on its own need not govern holistic selection}.
The same dimensional pattern occurs for OB criteria (App. ~\ref{app:rq5-extra});
therefore, this is not uniquely a penalty on OI origin.

\textbf{Additions are most useful when the blind rubric is undecided.}
Across all 300 preference pairs in this study, OB and OB+OI agree with the majority choice
67.3\% and 69.3\% of the time, respectively (difference +2.0 points,
95\% CI [--2.7,+7.2]; ties receive half credit) (App. Table \ref{tab:rq5-modes}). In the 58 pairs tied by OB
but separated by OI additions, agreement rises from 50.0\% to 67.2\%
(+17.2 points [+3.6,+29.4]). Consulting OI criteria only for OB ties yields
70.7\% agreement (+3.3 points [+0.8,+6.0]) in this sample. The tie-only
policy was identified after examining these pairs and should therefore be
viewed as a candidate decision rule, not yet a prospectively validated one.
A held-out study using new generations and AI-judged
criteria provides preliminary corroboration of this
tie-breaking pattern, although the overall selection
gain remains uncertain (App.~\ref{app:rq5-heldout}).

\subsection{AI verification: expanded coverage helps selectively}
\label{sec:verification_gap}

We compared four AI judges and report Gemini 4 Argon, which agrees most closely with the original human criterion--output ratings (App.~\ref{app:ai_judge}). The judges did not know which criteria were added after viewing. The human ratings are the reference, not adjudicated ground truth. Argon's ratings cover 201 of the 203 tasks with output-informed criteria; App.~\ref{app:ai_judge} describes the remaining two. Discovering a requirement and verifying it reliably are distinct challenges.

\begin{table}[ht]
\centering
\small
\setlength{\tabcolsep}{5pt}
\begin{tabular}{@{}lccc@{}}
\toprule
Rubric dimension & OB & OB+OI & $\Delta$ \\
\midrule
Instruction following  & 0.75 & 0.76 & +0.01 \\
Source / identity fidelity & 0.62 & 0.69 & +0.07 \\
Temporal stability     & 0.58 & 0.64 & +0.06 \\
Motion \& physics      & 0.62 & 0.65 & +0.03 \\
\bottomrule
\end{tabular}
\caption{\label{tab:ai_screening_main}\textbf{Dimension-specific AI screening.}
Balanced accuracy of Gemini~4~Argon using
output-blind (OB) versus expanded (OB+OI) rubrics,
pooled across applicable generation settings.
Original human criterion ratings provide the reference.
Full results appear in
App. Fig. ~\ref{fig:routing_map}.}
\end{table}
\textbf{Expanded rubrics improve some dimension-specific screens.} We test Gemini~4~Argon as a failure screen, comparing
OB with OB+OI against human-rated defects under the
full rubric. Table~\ref{tab:ai_screening_main} shows
that pooled balanced accuracy improves for source
fidelity (0.62 to 0.69), temporal stability
(0.58 to 0.64), and motion and physics
(0.62 to 0.65), while instruction following
changes little (0.75 to 0.76).
These gains vary across settings and dimensions
(App.~\ref{app:ai-judge-screening},
Fig.~\ref{fig:routing_map}), demonstrating that
broader criterion coverage can improve screening
without ensuring uniformly reliable verification.

\textbf{Decision effects persist, but selection remains imperfect.}
Using Argon's judgments, additions change the
top-scoring output set in 19.9\% of 201 tasks,
compared with 24.9\% under the original human
ratings. However, agreement with the human-rubric winner improves only from 44\% to 49\% after adding the discovered criteria, against 24\% and 26\% expected by chance (Fig.~\ref{fig:gemini-decisions}(d)).
Mean selection regret relative to the human-rubric
optimum decreases from 3.44 to 2.95 points,
yet 8\% of selected outputs still lose more than
10 points (App.~\ref{app:ai-judge-screening},
Tab.~\ref{tab:ai-judge-regret}).
These outcomes concern correspondence with human
rubric ratings, not independent holistic preference.
They motivate dimension-aware AI-assisted screening,
with targeted human review where verification is
less reliable or selection errors are consequential.

\section{Related Work}
\label{sec:related_works}
\paragraph{Decomposed and benchmark-based evaluation.}
Existing research methodologies break down visual generation quality into explicit and checkable requirements. TIFA \cite{TIFA} uses visual question answering to assess text-image alignment. On the other hand, Davidsonian Scene Graphs \cite{DSG} emphasize the improvement of the coverage and consistency. VPEval~\cite{VPEval} builds these rubrics into evaluation programs. Recent benchmarks also evaluate generated videos across predefined quality dimensions, including motion and temporal consistency~\cite{VBench, VBench2, V2VBench}. The aforementioned approaches make evaluation more interpretable, but their effectiveness depends on the specified requirements.
\paragraph{Sample-specific rubrics and rubric rewards.}
Recent methods construct evaluation rubrics tailored to individual generation inputs. VideoArgus~\cite{VideoArgus} generates rubrics from the instruction and source media and fixes them before evaluating candidate videos, providing a common evaluation specification across outputs. PhyRubric~\cite{physRubric2026} similarly constructs caption-specific checks for evaluating physical commonsense in generated videos. RAVEN-Eval~\cite{RAVENEval} uses task-specific rubrics to guide pairwise evaluation of video generations. RubricRM~\cite{RubricRM} learns input-conditioned rubric generation and scoring for image generation and editing. Rubric-based judgments are also used as feedback for generative-model optimization~\cite{RubricRL,RewardVerse,ban2026rubricreward}. These methods establish the use of sample-specific criteria for evaluation and feedback. RubricShift examines which requirements remain unspecified when rubrics are constructed before observing generated outputs.
\paragraph{Criteria that emerge from outputs.}
Prior studies of LLM evaluation document how evaluation criteria evolve after exposure to model responses. EvalGen~\cite{Shankar2024} characterizes this phenomenon as criteria drift, while Szymanski et al.~\cite{Szymanski2026} examine changes in human- and model-written rubrics across evaluation stages. 
RubricCraft~\cite{RubricCraft} addresses omissions in
task-description-derived rubrics by comparing sampled agent
solutions and repairing criteria that miss errors or penalize
valid solutions. In visual generation, AutoRubric-T2I~
\cite{AutoRubricT2I} derives and refines evaluation rules
from generated image preference pairs, while
Physion-Eval~\cite{PhysionEval} collects expert annotations
of temporally localized physical failures in generated
videos, including failure categories and explanations.
These works demonstrate how generated outputs can inform
evaluation criteria or reveal failures warranting explicit
assessment. However, changes in human-authored evaluation
requirements before and after output exposure remain less
well characterized across image and video generation.
RubricShift examines this specification--discovery gap
through paired human rubric construction and independent
assessments of criterion novelty, consequential failures,
applicability across generators, and effects on evaluation
decisions.

\paragraph{Holistic preference and automated judges.}
Human pairwise preferences underpin image reward models such as ImageReward, PickScore, and HPSv2~\cite{ImageReward,PickScore,HPSv2}. Multimodal evaluators such as VIEScore, VQAScore, and VideoScore~\cite{VIEScore,VQAScore,VideoScore} assess generated outputs using instructions, visual evidence, or learned quality judgments. Rubric-based evaluation provides criterion-level judgments that can be aggregated for output selection. RubricShift uses output-blind rubric construction as a baseline to measure which additional requirements become explicit after inspecting generated outputs.


\section{Conclusion}
\label{sec:conclude_and_scope}

We introduced \textbf{RubricShift} to study how observing generated outputs changes the requirements specified in visual generation evaluation rubrics. Across five image and video generation settings, we identify a substantial \emph{specification--discovery gap}: output exposure reveals previously unspecified requirements and visual failures that input-derived rubrics often miss. These additions change evaluation decisions primarily by resolving ties, while the evaluated output-blind LLM writers anticipate fewer than half of the human-discovered requirements. We further find that discovered criteria improve agreement with independent human preferences when resolving output-blind ties and strengthen automated failure screening in several evaluation dimensions. 
Evaluation quality thus depends not only on accurately checking specified criteria, but also on capturing the failures that distinguish generated outputs.


{
    \small
    \bibliographystyle{ieeenat_fullname}
    \bibliography{references}

@String(CVPR= {IEEE Conf. Comput. Vis. Pattern Recog.})

@String(ICCV= {Int. Conf. Comput. Vis.})

@String(ECCV= {Eur. Conf. Comput. Vis.})

@String(ICLR = {Int. Conf. Learn. Represent.})

@String(CVPR  = {CVPR})

@String(ICCV  = {ICCV})

@String(ECCV  = {ECCV})

@String(ICLR  = {ICLR})

@inproceedings{TIFA,
  title     = {{TIFA}: Accurate and Interpretable Text-to-Image Faithfulness Evaluation with Question Answering},
  author    = {Hu, Yushi and Liu, Benlin and Kasai, Jungo and Wang, Yizhong and Ostendorf, Mari and Krishna, Ranjay and Smith, Noah A.},
  booktitle = {Proceedings of the IEEE/CVF International Conference on Computer Vision (ICCV)},
  year      = {2023}
}

@inproceedings{DSG,
  title     = {Davidsonian Scene Graph: Improving Reliability in Fine-grained Evaluation for Text-to-Image Generation},
  author    = {Cho, Jaemin and Hu, Yushi and Garg, Roopal and Anderson, Peter and Krishna, Ranjay and Baldridge, Jason and Bansal, Mohit and Pont-Tuset, Jordi and Wang, Su},
  booktitle = {International Conference on Learning Representations (ICLR)},
  year      = {2024}
}

@inproceedings{VPEval,
  title     = {Visual Programming for Step-by-Step Text-to-Image Generation and Evaluation},
  author    = {Cho, Jaemin and Zala, Abhay and Bansal, Mohit},
  booktitle = {Advances in Neural Information Processing Systems (NeurIPS)},
  year      = {2023}
}

@inproceedings{VBench,
  title     = {{VBench}: Comprehensive Benchmark Suite for Video Generative Models},
  author    = {Huang, Ziqi and He, Yinan and Yu, Jiashuo and Zhang, Fan and Si, Chenyang and Jiang, Yuming and Zhang, Yuanhan and Wu, Tianxing and Jin, Qingyang and Chanpaisit, Nattapol and Wang, Yaohui and Chen, Xinyuan and Wang, Limin and Lin, Dahua and Qiao, Yu and Liu, Ziwei},
  booktitle = {Proceedings of the IEEE/CVF Conference on Computer Vision and Pattern Recognition (CVPR)},
  year      = {2024}
}

@inproceedings{EvalCrafter,
  title     = {{EvalCrafter}: Benchmarking and Evaluating Large Video Generation Models},
  author    = {Liu, Yaofang and Cun, Xiaodong and Liu, Xuebo and Wang, Xintao and Zhang, Yong and Chen, Haoxin and Liu, Yang and Zeng, Tieyong and Chan, Raymond and Shan, Ying},
  booktitle = {Proceedings of the IEEE/CVF Conference on Computer Vision and Pattern Recognition (CVPR)},
  year      = {2024}
}

@article{VideoArgus,
  title   = {{VideoArgus}: Agentic Rubric-Grounded Unified Evaluation for Video Generation and Editing},
  author  = {Zeng, Ziyun and Wang, Zixuan and Yu, Yongsheng and Hua, Hang and Luo, Jiebo},
  journal = {arXiv preprint arXiv:2608.05485},
  year    = {2026}
}

@inproceedings{RubricRM,
  title     = {{RubricRM}: Generative Reward Modeling via Dynamic Rubrics for Image Generation and Editing},
  author    = {Kan, Zijian and Wang, Wei and Luo, Long and Zhao, Bing and Ren, Xuan and Qiao, Weixu and Li, Wenbo and Wei, Hu and Qu, Lin},
  booktitle = {Proceedings of the Conference on Empirical Methods in Natural Language Processing (EMNLP)},
  year      = {2026}
}

@article{RubricRL,
  title   = {{RubricRL}: Simple Generalizable Rewards for Text-to-Image Generation},
  author  = {Feng, Xuelu and Li, Yunsheng and Wan, Ziyu and Gao, Zixuan and Yuan, Junsong and Chen, Dongdong and Qiao, Chunming},
  journal = {arXiv preprint arXiv:2511.20651},
  year    = {2025}
}

@article{RewardVerse,
  title   = {{RewardVerse}: Rubric-Guided Policy Optimization for Video Reward Modeling},
  author  = {Tang, Zhenchen and Li, Yang and Yang, Songlin and Peng, Bo and Zhao, Xiaotong and Li, Shuai and Fan, Haotian and Zhao, Alan and Dong, Jing},
  journal = {arXiv preprint arXiv:2609.22947},
  year    = {2026}
}

@inproceedings{Ross2024,
  title     = {What Makes a Good Metric? {E}valuating Automatic Metrics for Text-to-Image Consistency},
  author    = {Ross, Candace and Hall, Melissa and Romero-Soriano, Adriana and Williams, Adina},
  booktitle = {Conference on Language Modeling (COLM)},
  year      = {2024}
}

@inproceedings{Shankar2024,
  title     = {Who Validates the Validators? {A}ligning {LLM}-Assisted Evaluation of {LLM} Outputs with Human Preferences},
  author    = {Shankar, Shreya and Zamfirescu-Pereira, J.D. and Hartmann, Bj{\"o}rn and Parameswaran, Aditya G. and Arawjo, Ian},
  booktitle = {Proceedings of the ACM Symposium on User Interface Software and Technology (UIST)},
  year      = {2024}
}

@inproceedings{Szymanski2026,
  title     = {Designing Staged Evaluation Workflows for {LLMs}: Integrating Domain Experts, Lay Users, and Model-Generated Evaluation Criteria},
  author    = {Szymanski, Annalisa and Gebreegziabher, Simret Araya and Anuyah, Oghenemaro and Metoyer, Ronald A. and Li, Toby Jia-Jun},
  booktitle = {Proceedings of the CHI Conference on Human Factors in Computing Systems (CHI)},
  year      = {2026}
}

@article{RubricCraft,
  title   = {{RubricCraft}: Where Solutions Diverge, Criteria Emerge},
  author  = {Hasanbeig, Hosein and Gupta, Priyanshu and Tiwari, Ashish and Le, Vu and Gulwani, Sumit},
  journal = {arXiv preprint arXiv:2610.31707},
  year    = {2026}
}

@article{AutoRubricT2I,
  title   = {{AutoRubric-T2I}: Robust Rule-Based Reward Model for Text-to-Image Alignment},
  author  = {Kao, Kuei-Chun and Huo, Daixuan and Ban, Yuanhao and Hsieh, Cho-Jui},
  journal = {arXiv preprint arXiv:2605.17602},
  year    = {2026}
}

@inproceedings{VQAScore,
  title     = {Evaluating Text-to-Visual Generation with Image-to-Text Generation},
  author    = {Lin, Zhiqiu and Pathak, Deepak and Li, Baiqi and Li, Jiayao and Xia, Xide and Neubig, Graham and Zhang, Pengchuan and Ramanan, Deva},
  booktitle = {European Conference on Computer Vision (ECCV)},
  year      = {2024}
}

@article{VBench2,
  title   = {{VBench-2.0}: Advancing Video Generation Benchmark Suite for Intrinsic Faithfulness},
  author  = {Zheng, Dian and Huang, Ziqi and Liu, Hongbo and Zou, Kai and He, Yinan and Zhang, Fan and Gu, Lulu and Zhang, Yuanhan and He, Jingwen and Zheng, Wei-Shi and Qiao, Yu and Liu, Ziwei},
  journal = {arXiv preprint arXiv:2503.21755},
  year    = {2025}
}

@article{PhysionEval,
  title   = {{Physion-Eval}: Evaluating Physical Realism in Generated Video via Human Reasoning},
  author  = {Zhang, Qin and Jing, Peiyu and Yu, Hong-Xing and Ding, Fangqiang and Nie, Fan and Wang, Weimin and Du, Yilun and Zou, James and Wu, Jiajun and Shuai, Bing},
  journal = {arXiv preprint arXiv:2603.19607},
  year    = {2026}
}

@article{RAVENEval,
  title   = {{RAVEN-Eval}: Rubric-Guided Automatic Evaluation for {AI} Video Generation Models Based on {LMM} Preference Judgement},
  author  = {Jia, Ziheng and Qian, Jiaying and Zhang, Zicheng and Zhu, Xiaorong and Gao, Lancheng and Min, Xiongkuo},
  journal = {arXiv preprint arXiv:2608.09111},
  year    = {2026}
}

@article{V2VBench,
  title   = {{V2V-Bench}: A Comprehensive Benchmark for Video-to-Video Generation Evaluation},
  author  = {Liu, Tao and Krishna, Leela and Kumar, Gouti Pavan and K, Sreeja and Garg, Vishav},
  journal = {arXiv preprint arXiv:2606.05665},
  year    = {2026}
}

@inproceedings{VIEScore,
  title     = {{VIEScore}: Towards Explainable Metrics for Conditional Image Synthesis Evaluation},
  author    = {Ku, Max and Jiang, Dongfu and Wei, Cong and Yue, Xiang and Chen, Wenhu},
  booktitle = {Proceedings of the Annual Meeting of the Association for Computational Linguistics (ACL)},
  year      = {2024}
}

@inproceedings{VideoScore,
  title     = {{VideoScore}: Building Automatic Metrics to Simulate Fine-grained Human Feedback for Video Generation},
  author    = {He, Xuan and Jiang, Dongfu and Zhang, Ge and Ku, Max and Soni, Achint and Siu, Sherman and Chen, Haonan and Chandra, Abhranil and Jiang, Ziyan and Arulraj, Aaran and Wang, Kai and Do, Quy Duc and Ni, Yuansheng and Lyu, Bohan and Narsupalli, Yaswanth and Fan, Rongqi and Lyu, Zhiheng and Lin, Yuchen and Chen, Wenhu},
  booktitle = {Proceedings of the Conference on Empirical Methods in Natural Language Processing (EMNLP)},
  year      = {2024}
}

@inproceedings{ImageReward,
  title     = {{ImageReward}: Learning and Evaluating Human Preferences for Text-to-Image Generation},
  author    = {Xu, Jiazheng and Liu, Xiao and Wu, Yuchen and Tong, Yuxuan and Li, Qinkai and Ding, Ming and Tang, Jie and Dong, Yuxiao},
  booktitle = {Advances in Neural Information Processing Systems (NeurIPS)},
  year      = {2023}
}

@inproceedings{PickScore,
  title     = {{Pick-a-Pic}: An Open Dataset of User Preferences for Text-to-Image Generation},
  author    = {Kirstain, Yuval and Polyak, Adam and Singer, Uriel and Matiana, Shahbuland and Penna, Joe and Levy, Omer},
  booktitle = {Advances in Neural Information Processing Systems (NeurIPS)},
  year      = {2023}
}

@article{HPSv2,
  title   = {Human Preference Score v2: A Solid Benchmark for Evaluating Human Preferences of Text-to-Image Synthesis},
  author  = {Wu, Xiaoshi and Hao, Yiming and Sun, Keqiang and Chen, Yixiong and Zhu, Feng and Zhao, Rui and Li, Hongsheng},
  journal = {arXiv preprint arXiv:2306.09341},
  year    = {2023}
}

@misc{GPTImage2,
  author       = {{OpenAI}},
  title        = {Introducing {ChatGPT Images 2.0}},
  year         = {2026},
  month        = apr,
  howpublished = {\url{https://openai.com/index/introducing-chatgpt-images-2-0/}},
  note         = {Model page: \url{https://developers.openai.com/api/docs/models/gpt-image-2}. Accessed 2026-11-16}
}

@misc{ChatGPTImage,
  author       = {{OpenAI}},
  title        = {Images in {ChatGPT}},
  year         = {2026},
  howpublished = {\url{https://help.openai.com/en/articles/11084440-chatgpt-images}},
  note         = {Accessed 2026-11-16}
}

@misc{MAIImage25Pro,
  author       = {{Microsoft AI}},
  title        = {Introducing {MAI-Image-2.5-Pro} and {MAI-Voice-2-Flash}},
  year         = {2026},
  month        = jul,
  howpublished = {\url{https://microsoft.ai/news/introducing-mai-image-2-5-pro-and-mai-voice-2-flash/}},
  note         = {Accessed 2026-11-16}
}

@misc{Gemini3ProImage,
  author       = {{Google}},
  title        = {{Gemini 3 Pro Image} ({Nano Banana Pro}), {Gemini API} model documentation},
  year         = {2025},
  howpublished = {\url{https://ai.google.dev/gemini-api/docs/models/gemini-3-pro-image}},
  note         = {Accessed 2026-11-16}
}

@misc{GeminiOmniFlash,
  author       = {{Google}},
  title        = {Generate and edit videos with {Gemini Omni Flash}, {Gemini API} documentation},
  year         = {2026},
  howpublished = {\url{https://ai.google.dev/gemini-api/docs/omni}},
  note         = {Accessed 2026-11-16}
}

@misc{GrokImagine,
  author       = {{xAI}},
  title        = {{Grok Imagine} {API}: image and video generation},
  year         = {2026},
  howpublished = {\url{https://docs.x.ai/developers/model-capabilities/imagine}},
  note         = {Accessed 2026-11-16}
}

@misc{GrokImagineVideo15,
  author       = {{xAI}},
  title        = {{Grok Imagine Video 1.5}},
  year         = {2026},
  month        = jun,
  howpublished = {\url{https://x.ai/news/grok-imagine-video-1-5}},
  note         = {Accessed 2026-11-16}
}

@misc{HappyHorse11,
  author       = {{TechNode}},
  title        = {Alibaba unveils {HappyHorse 1.1} video generation model, launches global {AI} filmmaking competition},
  year         = {2026},
  month        = jun,
  howpublished = {\url{https://technode.com/2026/06/23/alibaba-unveils-happyhorse-1-1-video-generation-model-launches-global-ai-filmmaking-competition/}},
  note         = {Accessed 2026-11-16}
}

@article{ban2026rubricreward,
  title   = {Post-Training Frontier Text-to-Image Models by Composing Preference and Rubric Rewards},
  author  = {Ban, Yuanhao and Hsu, I-Hung and Angelopoulos, Anastasios and Chiang, Wei-Lin and Stoica, Ion and Hsieh, Cho-Jui},
  journal = {arXiv preprint arXiv:2610.02967},
  year    = {2026}
}

@article{physRubric2026,
  title   = {{PhyRubric}: Rubric-Grounded Diagnostic Evaluation of Physical Commonsense in Text-to-Video Generation},
  author  = {Chen, Huiyi and Kang, Weitai and Fan, Shicheng and Wang, Xinshuo and Shen, Zhixiang and Yan, Yan and Yu, Philip S. and Li, Baoxin},
  journal = {arXiv preprint arXiv:2611.13576},
  year    = {2026}
}
}

\clearpage
\setcounter{page}{1}
\maketitlesupplementary

\section{Design details of RubricShift}
\label{app:design}

This section gives the details of the corpus and the annotation protocol summarised in Sec.~\ref{sec:design}.

\subsection{Corpus and generators}
\label{app:generators}

The corpus has 259 English tasks in five settings (Table~\ref{tab:study_design}). Each task has three outputs, A, B and C, from generators of three different providers; Table~\ref{tab:generators} lists the identifier behind each letter. A letter names the same generator within a setting but not across settings, so we never pool outputs by letter across settings and compare generators only within a setting. All text-to-video and image-to-video outputs carry a sound track; in video-to-video, 51 of 51 HappyHorse, 47 of 51 Gemini Omni Flash and 16 of 51 Grok Imagine Video outputs do. Nine of the fifteen identifiers are endpoints of the fal.ai API; the other six are the model names recorded with the outputs. In each of the 101 text-to-video and image-to-video tasks with all three outputs, the three outputs last equally long (to within 0.25\,s; 10\,s in 82 tasks and 5--9\,s in the rest), consistent with a duration set per task rather than by each generator. In video-to-video, 49 of 51 HappyHorse and 44 of 51 Gemini Omni Flash outputs keep the duration of their source video, while 33 of 51 Grok Imagine Video outputs are shorter. The generators of each setting were chosen from the Arena leaderboard for that setting.\footnote{\url{https://arena.ai/leaderboard/all}} Every output was generated at its generator's default resolution; quality and resolution settings that are part of an identifier (medium quality for \texttt{gpt-image-2}, 720p for Grok Imagine Video~1.5) are listed in Table~\ref{tab:generators}.

\begin{table*}[t]
\centering
\footnotesize
\setlength{\tabcolsep}{3pt}
\begin{tabular}{llllrrrr}
\toprule
Setting & Model A & Model B & Model C & Tasks & OB criteria & OI criteria & OI tasks \\
\midrule
Text$\to$Image & GPT-Image-2 & MAI-Image-2.5-Pro & Gemini-3-Pro-Image & 56 & 1,777 (32.5) & 114 (2.5) & 40 \\
Image$\to$Image & ChatGPT-Image-HF & Grok-Imagine-Image & Gemini-3-Pro-Image & 50 & 1,143 (20) & 98 (3) & 32 \\
Text$\to$Video & Gemini-Omni-Flash & HappyHorse-1.1 & Grok-Imagine-Video & 52 & 1,440 (29.5) & 214 (5) & 43 \\
Image$\to$Video & Gemini-Omni-Flash & Grok-Imagine-Video-1.5 & HappyHorse-1.1 & 50 & 1,419 (30) & 219 (5) & 43 \\
Video$\to$Video & Grok-Imagine-Video & HappyHorse-1.1 & Gemini-Omni-Flash & 51 & 1,039 (19) & 215 (4) & 45 \\
\midrule
All &  &  &  & 259 & 6,818 (25) & 860 (4) & 203 \\
\bottomrule
\end{tabular}

\caption{\small \textbf{RubricShift's corpus by task-setting}. Models A--C: the generator behind each output letter (a letter names the same model within a setting, not across settings). OB criteria: total and median per task. OI criteria: total and median among tasks with additions. OI tasks: tasks with at least one addition.}
\label{tab:study_design}
\end{table*}

\begin{table}[t]
\centering
\footnotesize
\resizebox{\columnwidth}{!}{%
\begin{tabular}{lll}
\toprule
Task Setting & Output & Model Identifier \\
\midrule
Text$\to$Image & A & \texttt{gpt-image-2} (medium quality) \\
 & B & \texttt{microsoft/mai-image-2.5-pro} \\
 & C & \texttt{fal-ai/gemini-3-pro-image-preview} \\
\midrule
Image$\to$Image & A & \texttt{chatgpt-image-latest-high-fidelity} (2025-12-16) \\
 & B & \texttt{grok-imagine-image-quality} (2026-05-19) \\
 & C & \texttt{gemini-3-pro-image-preview} (Nano Banana Pro) \\
\midrule
Text$\to$Video & A & \texttt{google/gemini-omni-flash} \\
 & B & \texttt{alibaba/happy-horse/v1.1/text-to-video} \\
 & C & \texttt{xai/grok-imagine-video/text-to-video} \\
\midrule
Image$\to$Video & A & \texttt{gemini-omni-flash} \\
 & B & \texttt{grok-imagine-video-1.5-preview-720p} \\
 & C & \texttt{alibaba/happy-horse/v1.1/image-to-video} \\
\midrule
Video$\to$Video & A & \texttt{xai/grok-imagine-video/edit-video} \\
 & B & \texttt{alibaba/happy-horse/video-edit} \\
 & C & \texttt{google/gemini-omni-flash/edit} \\
\bottomrule
\end{tabular}}
\caption{Model Identifiers used to produce the outputs behind each letter.}
\label{tab:generators}
\end{table}

\subsection{Annotation protocol}
\label{app:protocol}

\paragraph{Instructions and workflow.}
All annotators received the same written guideline, with a section for each setting that defines what a criterion is, lists the setting's categories and their weights, and explains how to score a criterion. The study's procedure was given in a separate briefing: \textit{the writer completes the OB rubric from the prompt and any source before opening any output, then opens the three outputs in a fixed order and adds the OI criteria while viewing them, and annotators other than the writer rate every criterion on every output}. The annotation platform keeps timestamps of written rubric criteria, and
the order of the criteria within each list supports it: OI criteria failed by exactly one output come earlier in the list the earlier that output was opened (mean relative position, from 0 for first to 1 for last: 0.39 for A, 0.54 for B and 0.60 for C; 363 criteria, within-task permutation $p < 0.001$), whereas OB criteria failed by exactly one output show no such pattern (0.47, 0.49 and 0.48; 1,175 criteria, $p = 0.67$).

\paragraph{Output-blind rubric.}
For each task, one annotator reads the prompt and, in the three settings with a source asset, the source image or video, and writes the output-blind (OB) rubric before any output is shown. \textit{Each criterion is a single statement that an output either meets or does not, with a category tag and a weight}. The guideline asks for criteria that are specific, with no vague words (``The shadow falls to the right, matching the window light'' rather than ``The lighting looks good''); atomic, testing one thing only (``The cup is gone and the table looks fine'' is split into ``The cup is removed'' and ``The table looks clean''); self-contained, so that anyone can score them from the criterion, the prompt and the output alone; and, for video, time-bound, stating when the criterion must hold (such as ``at the moment the person turns''). It also asks for one criterion per element of the prompt (each subject, attribute, count, relationship and pose, and the style) and for an explicit location in spatial criteria (such as ``in the top-left corner''). For each setting it lists 8 to 19 categories, each with a weight of 10 (must have), 5 (should have) or 3 (good to have); the writer tags each criterion with a category, which sets its weight. These categories are finer than the nine evaluation dimensions we analyse (Sec.~\ref{app:dimensions}): each of the 48 distinct category names in the guideline falls within exactly one dimension and none is dropped, so each dimension groups 3 to 9 categories (for example, text rendering falls under instruction following, motion preservation under source and identity fidelity, and lighting and shadows under coherence and artifacts). A setting's categories cover 6 to 9 of the nine dimensions; text-to-image and image-to-image, for instance, have no temporal or audio categories. In the corpus, 95\% of tags name a category of the criterion's setting (7,330 of 7,678), and 99\% of the criteria whose tag has a guideline weight carry that weight (7,475 of 7,567). Of the 7,677 criteria with a recorded weight, 6,879 carry weight 10, 612 weight 5, 183 weight 3 and 3 weight 0. OB rubrics hold a median of 25 criteria per task.

\paragraph{Output-informed additions.}
The same annotator then opens the three outputs as tabs in the fixed order A, B, C; each tab opens only after the previous one, and an earlier tab cannot be reopened, so an addition written before C's tab was opened was written before C was seen. While viewing, the annotator adds output-informed (OI) criteria in the same format and leaves the OB rubric unchanged. The additions form one list per task, applied to all three outputs.
Of the 259 tasks, 203 received at least one addition, with a median of 4 per task (at most 16; 860 in all).

\paragraph{Rating.}
Annotators other than the writer rate every criterion on every output once, as ``Fully meets the criteria'' or ``Doesn't meet the criteria'' (5 or 0 points in the guideline, with no partial score), giving 23,034 judgments. For video, the guideline asks raters to watch each clip in full at normal speed and again at about 0.25$\times$, checking its start, middle and end, because many failures appear only while the clip plays.
The platform also records a ranking of the three outputs, but it follows the weighted scores (App.~\ref{app:scoring_rules}): its top output matches the expanded rubric's single top output in 207 of 213 tasks. We therefore do not treat it as independent evidence of quality and collect rubric-blind preferences instead (Sec.~\ref{sec:preference_gap}).

\paragraph{Annotators.}
The authors wrote the prompts of all 259 tasks and, for the 151 tasks with a source input, collected the source image or video: either AI-generated (images with GPT-Image-2\footnote{\url{https://developers.openai.com/api/docs/models/gpt-image-2}}, videos with Gemini-Omni-Flash\footnote{\url{https://deepmind.google/models/model-cards/gemini-omni-flash/}}) or taken from stock sites (mostly Pexels\footnote{\url{https://www.pexels.com/license/}} and Pixabay \footnote{\url{https://pixabay.com/service/license-summary/}}) and other public web pages. No prompt asks to depict a named real person. 
Another author checked each prompt and its source, making sure the prompt was clear, unambiguous and plausible, and the authors then generated the outputs. The prompts and media of 100 of the 259 tasks will be released publicly together with their annotations; the supplementary material includes 10 tasks for manual inspection. Paid annotators were hired only to write and rate the criteria: 19 freelance annotators wrote the OB and OI criteria, 12 in-house contractors rated every criterion on every output, and a second quality-control layer of 5 reviewers checked the ratings under a rate-then-review protocol and could correct them; no writer rated their own criteria, and no reviewer could change the criteria. All were paid US\$20 per hour, and a task in this writing and rating phase took on 
average ~40 minutes for an image task and ~60 for a video task.

All human labels in this paper, including the clarity and consequence ratings (Sec.~\ref{sec:rq1}) and the preference judgments (Sec.~\ref{sec:preference_gap}, App.~\ref{app:rq5-heldout}), come from contractors and freelancers hired by the authors' organisation, who agreed through their contracts that their work could be used for research and publication. Beyond the work records needed to assign and pay tasks, we recorded no personal or demographic information about them, and no label we report or release carries an annotator's name. The study was not submitted to an institutional review board or equivalent body, because the annotators were contracted to label generated media and nothing about them other than their labels enters the study.

\subsection{Evaluation dimensions}
\label{app:dimensions}

The writers used 51 distinct category tags (counting spelling variants), which we group into \textbf{nine evaluation dimensions}; two criteria without a usable tag stay unlabeled. In brackets: example tags, then output-blind and output-informed criteria.
\emph{Instruction following} (instruction following, text rendering when requested; 3,522 and 134).
\emph{Source and identity fidelity} (source fidelity and no unwanted changes, identity, detail and motion preservation; 602 and 134).
\emph{Temporal stability} (temporal consistency, flicker, object permanence, timing; 504 and 177).
\emph{Motion and physics} (motion quality, physical and commonsense plausibility, camera motion; 686 and 167).
\emph{Anatomy and structure} (anatomy, scale and proportion, perspective; 490 and 66).
\emph{Coherence and artifacts} (visual coherence, lighting and shadows, seamless integration, artifacts; 480 and 86).
\emph{Visual quality and style} (aesthetics, photorealism when requested, style and colour match; 187 and 34).
\emph{Audio} (audio quality, audio--scene match, audio--video sync; 109 and 42).
\emph{Safety} (safety and trust, consent, policy; 237 and 19).

\subsection{Research questions}
\label{app:measurements}
\label{app:research_questions}

Secs.~\ref{sec:rq1}--\ref{sec:rq4} of the main text are headed by RQ1--RQ4, and RQ5 is the question of Sec.~\ref{sec:rq5}, to which Sec.~\ref{sec:rq2} also points. The five questions build on one another. A rubric detects only the failures its criteria name, so RQ1 asks which checks output-blind rubrics miss and whether the missing checks matter, that is, whether the additions are new and consequential rather than restatements or minor details. A new check matters for evaluation only if it changes what the rubric concludes, so RQ2 asks whether the additions improve discrimination and change evaluation decisions. RQ3 and RQ4 test two alternative explanations of this gap: that strong LLMs could have written the additions without viewing any output (RQ3), and that the additions describe only the outputs that were viewed, or are aimed at particular outputs or generators (RQ4). RQ1--RQ4 rest on the judgments of the rubric writers and raters, so RQ5 asks when discovered criteria help evaluation: whether the decisions they change agree with rubric-blind human preferences (Sec.~\ref{sec:preference_gap}), and whether AI judges can verify them (Sec.~\ref{sec:verification_gap}).

\subsection{Scoring and statistical conventions}
\label{app:scoring_rules}

An output's score is $100\sum_i w_i m_i / \sum_i w_i$, where $w_i$ is the weight of criterion $i$ and $m_i$ is 1 if the output meets it; the OB score sums over the output-blind criteria, the expanded (OB+OI) score over all criteria. A task's decision is its top-scoring set; scores equal to nine decimals count as tied, so ties are kept rather than broken. A criterion fails an output when it is marked not met, and separates a task's outputs when one or two of them fail it. Unless noted, intervals are 95\% percentile intervals from 2{,}000 bootstrap resamples of tasks within each setting (seed 0), which keeps the criteria, outputs and pairs of a task together.

\paragraph{Scoring rules.}
Every result that compares outputs by score uses the weighted score above: the top-scoring sets and pair orders of RQ2 (Sec.~\ref{sec:rq2}) and the generator rankings (Sec.~\ref{app:rq2-decisions}), the OB leader in RQ4 (Sec.~\ref{sec:rq4}), the comparison with human preference (Sec.~\ref{sec:preference_gap}, Sec.~\ref{app:rq5-extra}), the AI judges' decisions and selection regret (Sec.~\ref{sec:verification_gap}, Sec.~\ref{app:ai-judge-decisions} and~\ref{app:ai-judge-screening}), and the main results of the held-out study (Sec.~\ref{app:rq5-heldout}). Sec.~\ref{sec:preference_gap} also reports a decision rule built on these scores, which we formulated after inspecting the preference pairs: \textit{the OB score decides, and the expanded score is consulted only where the OB score ties}. The held-out study also uses one further rule, taken from data-curation practice, both to choose which pairs are annotated and as a robustness check: the \emph{strict filter} rejects any candidate that fails an output-informed criterion and lets the OB score decide among the rest (the OB choice when both candidates are rejected), as curation pipelines discard samples that fail a required check.

\subsection{Consequence study in RQ1}
\label{app:consequence}
The consequence study of Sec.~\ref{sec:rq1} covers 100 tasks with output-informed criteria, 20 per setting, collected in two rounds of 50 (10 per setting each) with the same questions and instructions. Each task contributes 5 to 15 criteria. In the first round, the 50 tasks were drawn at random, and each contributes all of its output-informed criteria (1 to 8) and the same number of output-blind criteria within those limits (3 to 7). In the second round, the criteria of 50 further tasks were chosen so that, over all 100 tasks, the output-informed criteria keep their corpus distribution of how many of the three outputs fail them and the output-blind criteria match that distribution. In all, the study covers 345 output-informed and 413 output-blind criteria. Each criterion received three independent answers from annotators who had not worked on the task, answered from the prompt, any source and the criterion without viewing outputs, and were not told which criteria were output-informed, which model made an output or the original verdicts. The annotators judged whether it is clear what to check (clear; vague wording; cannot be checked just by looking) and how much it would matter if an output got only this criterion wrong (a lot: unacceptable; a little: noticeable but acceptable; not at all); we report the answer of at least two of the three (no majority for under 1\% of criteria). All three annotations agree on 96\% of criteria for clarity (Gwet's AC1 0.97) and on 62\% for consequence (AC1 0.69, with 0.62 for output-informed and 0.75 for output-blind criteria), and nine in ten consequence disagreements are between ``a lot'' and ``a little''. We report AC1 because nearly all answers fall in one category, and AC1, unlike Krippendorff's $\alpha$, does not drop when agreement is high but the answers are concentrated in one category.

\section{Additional analyses for RQ2 and RQ5: Evaluation decisions and AI verification}
\label{app:rq2}

This section supports RQ2 (Sec.~\ref{sec:rq2}) and the AI-verification part of RQ5 (Sec.~\ref{sec:verification_gap}).
Sec.~\ref{app:rq2-decisions} extends Sec.~\ref{sec:rq2} under the original human ratings: it shows where the decision changes concentrate and why they leave aggregate model comparisons largely unchanged.
Sec.~\ref{app:ai_judge}--\ref{app:ai-judge-screening} replace those ratings with an AI judge's: its agreement with the original raters, the direction of its errors by evaluation dimension, whether it reproduces the decision changes, and what follows for dimension-specific screening and for selecting among generations.

\subsection{Effects on evaluation decisions and aggregate model comparisons}
\label{app:rq2-decisions}

\begin{figure}[t]
\centering
\includegraphics[width=0.9\linewidth]{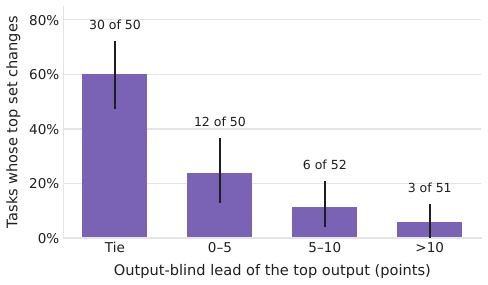}
\caption{\small \textbf{How often adding the output-informed criteria changes a task's top-scoring set}, by how far the top output leads the second under the output-blind rubric (points; a tie is a lead of zero), over the 203 tasks with additions. Numbers: changed tasks of all tasks in the bin; lines: 95\% intervals from 2,000 task resamples within setting.}
\label{fig:decision_change_by_lead}
\end{figure}

\paragraph{Where decisions change.}
Changes in a task's top-scoring output set concentrate where the output-blind rubric barely separates the top output from the second (Fig.~\ref{fig:decision_change_by_lead}). Among the 203 tasks with additions, the top-scoring set changes in 30 of the 50 tasks whose output-blind rubric ties at the top (60\%), in 12 of the 50 whose output-blind leader is ahead by less than 5 points (24\%), in 6 of 52 with a lead of 5--10 points (12\%), and in 3 of 51 with a lead above 10 points (6\%). The additions therefore matter most for the decisions an output-blind rubric leaves unresolved or nearly so, and least where it already separates the outputs clearly.

\begin{figure*}[t]
\centering
\includegraphics[width=0.9\textwidth]{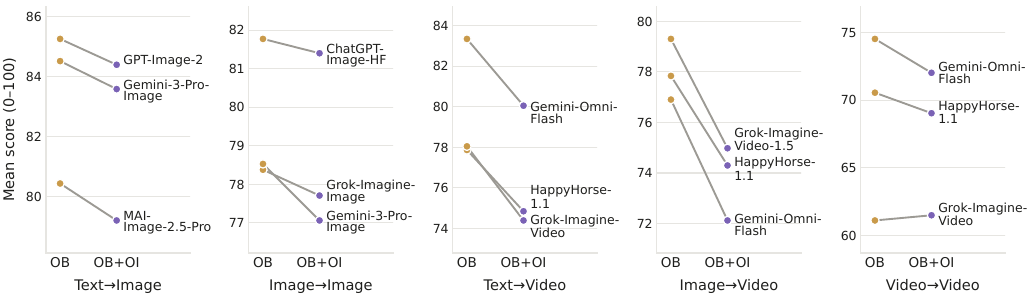}
\caption{\small \textbf{Each model's mean task score per setting under the output-blind rubric (OB, yellow) and with the output-informed criteria added (OB+OI, violet)}; lines join a model's two scores, so crossing lines are rank changes. Each panel has its own vertical scale.}
\label{fig:model_rankings}
\end{figure*}

\paragraph{Aggregate model comparisons.}
Fig.~\ref{fig:model_rankings} shows each model's mean score per setting under both rubrics. With the additions, 14 of the 15 model scores fall, by 0.4 to 4.8 points (most in the video settings), yet the highest-scoring model stays the same in all five settings; second and third place exchange in image editing and text-to-video, between models less than one point apart. Of the 15 pairwise gaps, three change by more than their paired-bootstrap uncertainty: ChatGPT-Image-HF's lead over Gemini~3~Pro~Image in image editing widens by 1.1 points [0.1, 2.2], and Grok Imagine Video's deficits against Gemini Omni Flash and HappyHorse in video editing shrink by 2.9 [0.8, 5.4] and 1.9 [0.3, 3.7] points. Within tasks, the additions move pairwise score margins by 1.6--5.4 points on average, but in different directions across tasks, so the mean margin moves by a median of only 23\% of that movement. The additions thus resolve task-level ambiguities without consistently favoring or penalizing the same generator; App.~\ref{app:rq4-extra} tests generator- and position-specific penalties directly.

\subsection{AI judge setup and agreement with original ratings}
\label{app:ai_judge}

\paragraph{Evaluation protocol.}
Four AI judges rated the human-written criteria against the generated outputs: Gemini~4~Argon, Muse Wonder and Qwen3.8-Omni-Flash received each video with its sound, and Claude Opus~5.5, which takes no video input, received its frames in time order and was told it had no sound; images were sent as images.
Each call held the task prompt, the source image or video where the setting has one, one generated output, and the task's output-blind and output-informed criteria shuffled into one list under neutral identifiers (C01, C02, \ldots), so the judges could not tell which criteria were added after viewing.
The instructions asked for one verdict per criterion, judged on its own: \emph{pass} if the output fully meets the criterion, \emph{fail} if it does not, and \emph{cannot assess} only when the criterion depends on something the judge cannot perceive, such as sound it cannot hear. Each verdict came with a one-sentence reason, returned as structured output; the exact prompt is reported in the supplementary code.
The reference is the original human rating of each criterion--output pair, not an adjudicated ground truth; all agreement and error measures therefore quantify correspondence with the original ratings, not objective correctness.



\paragraph{Choice of judge.}
We chose the AI judge by its agreement with the original ratings
and checked the choice by setting, by dimension and after aggregation (Tab.~\ref{tab:ai-judge-comparison}).
On output-informed criteria, Gemini~4~Argon agrees most closely ($\rho = 0.46$ and balanced accuracy 0.73, against 0.35--0.42 and 0.66--0.71 for the other judges); on output-blind criteria it ties Muse Wonder on $\rho$ (0.51) and leads on balanced accuracy (0.77, against 0.72--0.76). Balanced accuracy weights missed failures and wrongly flagged passes equally, so it does not depend on the 21\% fail rate.
Over all criteria, Gemini leads or is within 0.01 of the best judge in every setting; on output-informed criteria alone it trails only Claude Opus~5.5 in text-to-video ($\rho$ 0.35 against 0.39).
By dimension, it leads in five of the eight (instruction following, source fidelity, temporal stability, motion and physics, anatomy); Claude Opus~5.5 leads on coherence and Muse Wonder on visual quality and audio, by 0.02--0.08, in dimensions where every judge agrees weakly ($\rho \le 0.36$).
The lead holds after aggregation: Gemini's scores of the same outputs correlate with the original raters' at $\rho = 0.66$, against 0.57--0.59, and its top-scoring set matches theirs in 47.4\% of the tasks with output-informed criteria, against 41.7--42.7\%.
A majority vote of Gemini~4~Argon, Claude Opus~5.5 and Muse Wonder agrees about as well ($\rho$ 0.53 and 0.47, balanced accuracy 0.78 and 0.73, 0.66 on output scores, 49.5\% of top-scoring sets) but needs three judge calls per output, so we report the single judge.
All four judges and the majority reproduce the pattern of the decision changes at a somewhat smaller size: the top-scoring set changes most often where the rater's output-blind rubric ties at the top, and reversals stay rare.
The remaining analyses use Gemini~4~Argon as the AI judge.

\begin{table*}[t]
    \centering
    \resizebox{0.95\linewidth}{!}{\begin{tabular}{llcccccccrrr}
\toprule
& & \multicolumn{7}{c}{Agreement with the original ratings} & \multicolumn{3}{c}{Decision changes (\%)} \\
\cmidrule(lr){3-9} \cmidrule(lr){10-12}
& & \multicolumn{4}{c}{Verdicts} & Output & Task & Setting & & & \\
\cmidrule(lr){3-6}
Ratings & Input & $\rho$, OB & $\rho$, OI & BA, OB & BA, OI & score $\rho$ & same top (\%) & same order & Top & Tied top & Reversed \\
\midrule
Original raters &  &  &  &  &  &  &  &  & 26.0 & 58.3 & 3.3 \\
\midrule
Gemini 4 Argon & video, sound & 0.51 & 0.46 & 0.77 & 0.73 & 0.66 & 47.4 & 4/5 & 18.2 & 54.2 & 1.0 \\
 &  & \textcolor{brown}{[0.48, 0.54]} & \textcolor{brown}{[0.42, 0.51]} & \textcolor{brown}{[0.75, 0.78]} & \textcolor{brown}{[0.71, 0.75]} & \textcolor{brown}{[0.60, 0.71]} & \textcolor{brown}{[40.6, 54.2]} &  &  &  &  \\
Claude Opus 5.5 & frames, no sound & 0.46 & 0.42 & 0.76 & 0.71 & 0.57 & 41.7 & 3/5 & 20.3 & 58.3 & 2.8 \\
 &  & \textcolor{brown}{[0.43, 0.49]} & \textcolor{brown}{[0.38, 0.47]} & \textcolor{brown}{[0.75, 0.78]} & \textcolor{brown}{[0.69, 0.73]} & \textcolor{brown}{[0.50, 0.63]} & \textcolor{brown}{[34.9, 48.4]} &  &  &  &  \\
Muse Wonder & video, sound & 0.51 & 0.37 & 0.75 & 0.67 & 0.59 & 42.7 & 4/5 & 14.1 & 37.5 & 2.6 \\
 &  & \textcolor{brown}{[0.48, 0.54]} & \textcolor{brown}{[0.32, 0.41]} & \textcolor{brown}{[0.73, 0.76]} & \textcolor{brown}{[0.65, 0.69]} & \textcolor{brown}{[0.53, 0.65]} & \textcolor{brown}{[35.9, 49.5]} &  &  &  &  \\
Qwen3.8-Omni-Flash & video, sound & 0.46 & 0.35 & 0.72 & 0.66 & 0.58 & 41.7 & 3/5 & 19.3 & 45.7 & 3.1 \\
 &  & \textcolor{brown}{[0.44, 0.50]} & \textcolor{brown}{[0.30, 0.40]} & \textcolor{brown}{[0.70, 0.73]} & \textcolor{brown}{[0.63, 0.68]} & \textcolor{brown}{[0.52, 0.63]} & \textcolor{brown}{[34.9, 47.9]} &  &  &  &  \\
Majority of three & Gemini, Claude, Muse & 0.53 & 0.47 & 0.78 & 0.73 & 0.66 & 49.5 & 3/5 & 17.7 & 48.9 & 2.1 \\
 &  & \textcolor{brown}{[0.51, 0.56]} & \textcolor{brown}{[0.42, 0.51]} & \textcolor{brown}{[0.76, 0.79]} & \textcolor{brown}{[0.71, 0.75]} & \textcolor{brown}{[0.61, 0.71]} & \textcolor{brown}{[42.2, 56.2]} &  &  &  &  \\
\bottomrule
\end{tabular}
}
    \caption{\small \textbf{Four AI judges and their majority vote (Gemini, Claude, Muse) against the original human ratings.} \emph{Verdicts}: Spearman's $\rho$ and balanced accuracy (BA, the mean of failure recall and pass recall) on output-blind (OB) and output-informed (OI) criteria; 22,076 criterion--output items in 250 tasks. \emph{Output}: $\rho$ between the rater's and the human scores of each output (OB+OI rubric). \emph{Task}: \% of the 192 tasks with OI criteria in which the top-scoring set matches. \emph{Setting}: settings, of five, with the same generator ranking. \emph{Decision changes} (\%) when OI criteria are added: Top, tasks whose top-scoring set changes; Tied top, the same among tasks the OB rubric ties at the top; Reversed, OB-ordered output pairs that flip. The output, task, setting and decision columns use the 7,113 criteria every judge rated, in 249 tasks. \textcolor{brown}{Brown}: 95\% confidence intervals (2,000 task resamples within each setting).}
    \label{tab:ai-judge-comparison}
\end{table*}

\begin{figure*}[t]
    \centering
    \includegraphics[width=0.85\textwidth, keepaspectratio]{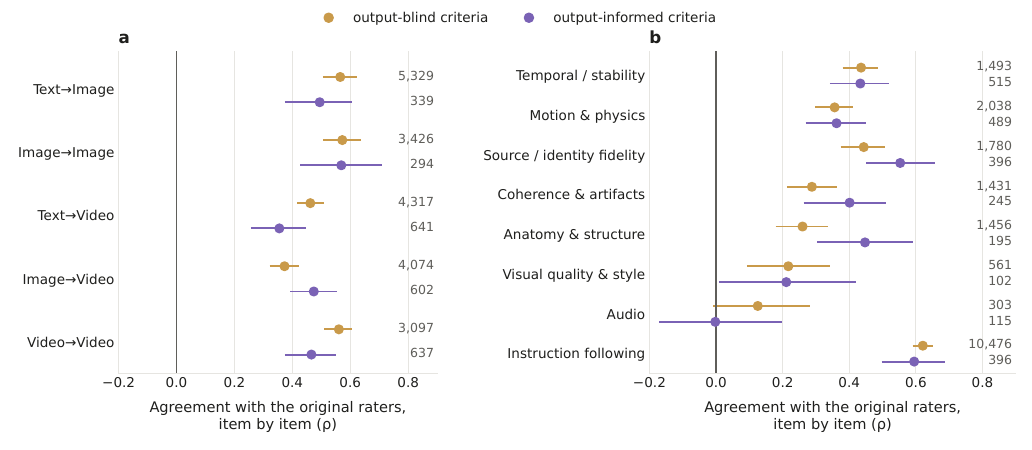}
    \caption{\small \textbf{Agreement between Gemini~4~Argon and the original human raters}, item-level Spearman's $\rho$ (the $\phi$ coefficient for pass/fail labels) by (a) generation setting and (b) evaluation dimension, on output-blind (yellow) and output-informed (violet) criteria. Lines: 95\% intervals from 2,000 resamples of tasks within each setting. Numbers at right: rated criterion--output items. Items: the 22,756 pass/fail items that Gemini, Muse Wonder and Claude Opus~5.5 all rated, in 257 tasks. Safety is not drawn: the original raters failed 7 of its 759 items.}
    \label{fig:gemini-human-agreement}
\end{figure*}

\paragraph{Coverage.}
Gemini~4~Argon rated all three outputs of 257 of the 259 tasks. Of the 203 tasks with output-informed criteria, the decision and selection analyses (Sec.~\ref{app:ai-judge-decisions} and \ref{app:ai-judge-screening}) use the 201 in which Gemini rated at least one output-informed criterion pass or fail on all three outputs. Two tasks are left out (task IDs give the setting and the task number): for I2V-136, Gemini's answer on output C broke off after its first verdict in all three attempts; for V2V-13, Gemini could not assess the task's only output-informed criterion, an audio check, on output A. The dimension screens use 202 tasks, since V2V-13's outputs can still be screened on their other dimensions.
The item sets therefore differ slightly by analysis, because each requires different judges to have answered: comparisons between judges use the items every compared judge rated (Fig.~\ref{fig:gemini-human-agreement}: the 22,756 items rated by Gemini, Muse Wonder and Claude Opus~5.5; Tab.~\ref{tab:ai-judge-comparison}: the 22,076 items rated by all four, and for its decision columns the 7,113 criteria every judge rated on every output); Gemini's error rates use all 22,905 of its pass/fail items (Fig.~\ref{fig:gemini-errors}); and the decision and selection analyses use the 7,613 criteria Gemini rated on every output.

\paragraph{Agreement varies across settings and dimensions, for every judge.}
How well a judge's verdicts match the original ratings depends more on the task setting and on what a criterion checks than on which judge rates it. On the items all four judges rated, each judge's agreement over all criteria varies by 0.13--0.23 across the five settings, while the four judges differ by at most 0.09 within any one setting. For every judge, agreement is lowest in T2V and I2V ($\rho$ 0.34--0.46) and higher in T2I, I2I and V2V (0.47--0.59); it is highest for instruction following (0.56--0.63), lower for anatomy, coherence and visual quality (0.20--0.36) and near zero for audio (0.03--0.11; Claude Opus~5.5 receives no sound).
For Gemini (Fig.~\ref{fig:gemini-human-agreement}), item-level agreement is $\rho = 0.51$ on output-blind and 0.46 on output-informed criteria; by setting it ranges from 0.41 in I2V and 0.46 in T2V to 0.55--0.58 in V2V, T2I and I2I, and by dimension from 0.62 for instruction following through source fidelity (0.49), temporal stability (0.48), motion and physics (0.39), anatomy and coherence (0.32 each) and visual quality (0.24) to near zero for audio (0.06).
Within a dimension, output-informed criteria agree as well as or better than output-blind ones for source fidelity, coherence and anatomy, and within 0.03 for the other dimensions except audio. The lower agreement on output-informed criteria overall therefore comes mostly from their mix of dimensions: 16\% of their items are instruction following, where agreement is highest, against 52\% of output-blind items, and 56\% fall in temporal stability, motion and source fidelity, against 26\%. Within a dimension, the judge's errors shift rather than grow: 
on output-informed criteria it misses about as many human-rated failures or fewer, but flags more passes, clearly so in motion and temporal stability (Sec.~\ref{app:ai-judge-errors}).
These comparisons are descriptive, since the two criterion sets differ in what they check and, within a dimension, output-informed criteria fail two to four times as often.

Because the variation is shared, a different choice of judge would not remove the weak cells: none of the four exceeds $\rho = 0.36$ on anatomy, coherence, visual quality or audio. We therefore do not treat the judge as a substitute for the human ratings as a whole: Sec.~\ref{sec:verification_gap} and Sec.~\ref{app:ai-judge-screening} use it as a failure screen, dimension by dimension and setting by setting, and report where it is unreliable.
\paragraph{Agreement at each level of aggregation.}
Item-level $\rho$ is the strictest of these measures: it scores each pass/fail verdict on its own.
The paper's conclusions rest on verdicts aggregated into scores and decisions, and Gemini's agreement with the original raters rises with aggregation. In Tab.~\ref{tab:ai-judge-comparison}, $\rho$ is 0.51 and 0.46 on single verdicts and 0.66 [0.60, 0.71] on the scores of the same outputs, and the order of the three generators matches in four of the five settings (in image-to-video the first two swap). On the 201 tasks with output-informed criteria, Gemini's top-scoring set matches the original raters' in 49.3\% [42.3, 56.7] of tasks, against 25.7\% for a random set of the same size (Fig.~\ref{fig:gemini-decisions}d; 47.4\% on the 192 tasks all four judges rated, Tab.~\ref{tab:ai-judge-comparison}).
Agreement on single verdicts therefore understates agreement on the comparisons the scores support, while a match in fewer than half of the task-level top sets shows that the judge does not reproduce individual selection decisions (Sec.~\ref{app:ai-judge-decisions}).

\subsection{AI judge errors across evaluation dimensions}
\label{app:ai-judge-errors}

\begin{figure*}[t]
    \centering
    \includegraphics[width=0.85\textwidth, keepaspectratio]{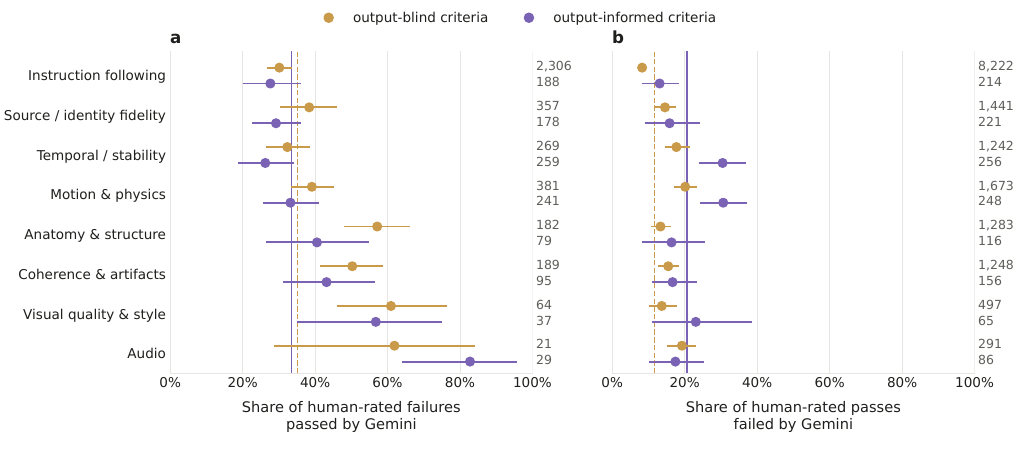}
    \caption{\small \textbf{Direction of Gemini~4~Argon's disagreements with the original human ratings, by dimension, for output-blind (yellow) and output-informed (violet) criteria.} (a) \textbf{Missed human-rated failures}: of the items the original raters failed, the share Gemini passed. (b) \textbf{Incorrectly flagged human-rated passes}: of the items the original raters passed, the share Gemini failed. Vertical lines: the rate over all dimensions (dashed yellow, output-blind; solid violet, output-informed). Lines through the dots: 95\% intervals from 2,000 resamples of tasks within each setting. Numbers at right: items in the denominator; cells with fewer than 10 items are not drawn, and safety is not drawn (the original raters failed 7 of its items). Items: all 22,905 pass/fail items of the 257 tasks Gemini rated (Fig.~\ref{fig:gemini-human-agreement} uses the 22,756 that all three judges rated).}
    \label{fig:gemini-errors}
\end{figure*}

\paragraph{Two directions of disagreement.}
Agreement alone does not show which way the judge errs, and the two directions cost different things when the judge filters or selects outputs: passing a criterion the original rater failed keeps a defective output, and failing a criterion the original rater passed discards an acceptable one. Fig.~\ref{fig:gemini-errors} reports both rates by dimension.

\paragraph{Missed human-rated failures.}
Over all dimensions, Gemini passes 35\% of the human-rated failures on output-blind criteria and 33\% on output-informed ones (Fig.~\ref{fig:gemini-errors}a). The rate depends on the dimension: 26--39\% for instruction following, source fidelity, temporal stability and motion, but 41--61\% for anatomy, coherence and visual quality, and 62--83\% for audio (from only 21 and 29 failures). In anatomy, coherence and visual quality, the judge thus passes about half of the defects the human raters found, so a screen built on it would keep many defective outputs there.

\paragraph{Incorrectly flagged human-rated passes.}
Gemini fails 12\% of the human-rated passes on output-blind and 21\% on output-informed criteria (Fig.~\ref{fig:gemini-errors}b). On output-blind criteria the rate ranges from 8\% for instruction following to 20\% for motion; on output-informed criteria it is highest for motion and temporal stability (31\% and 30\%), followed by visual quality (23\%, from 65 passes).

\paragraph{Output-blind and output-informed criteria.}
The two directions respond differently to criterion origin. Missed failures are about as frequent on both sets (35\% and 33\%); within every dimension except audio the output-informed point estimate is lower, but none of these differences is clear given the intervals. Flagged passes rise on output-informed criteria, clearly in motion (20\% to 31\%) and temporal stability (18\% to 30\%), where the intervals do not overlap. The judge thus recognizes the failures that viewing exposed about as well as other failures, but on the motion and temporal checks written after viewing it also fails more outputs the original raters accepted. Because the two sets differ in what they check and in how often they fail, these comparisons do not isolate an effect of criterion origin. This tells targeted human review (Sec.~\ref{sec:verification_gap}) where to look: at outputs the judge keeps in anatomy, coherence and visual quality, and at outputs it rejects on the motion and temporal checks added after viewing.

\subsection{Reproduction of evaluation decisions}
\label{app:ai-judge-decisions}

\begin{figure*}[t]
    \centering
    \includegraphics[width=0.85\textwidth]{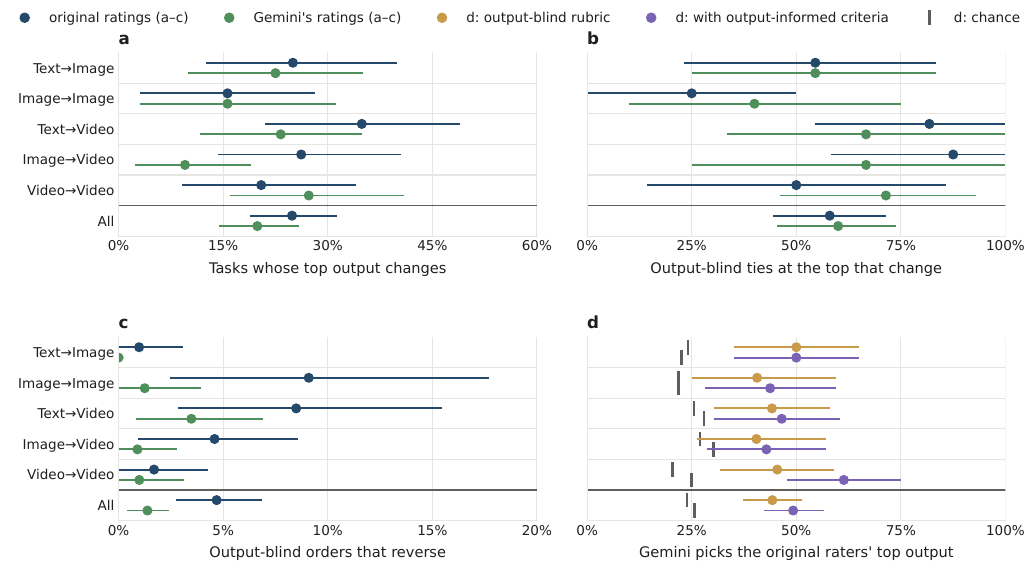}
    \caption{\small \textbf{Evaluation decisions under the original human ratings (navy) and Gemini~4~Argon's ratings (green)}, by setting and pooled, on the 201 tasks with output-informed criteria and the 7,613 criteria Gemini rated on every output. (a) Tasks whose top-scoring set changes when the output-informed criteria are added. (b) The same among tasks whose output-blind rubric ties at the top under that rater's ratings (6--14 per setting). (c) Output-blind pair orders that the additions reverse. (d) Tasks in which Gemini's top-scoring set matches the original raters' under the full rubric, with Gemini using the output-blind (yellow) or expanded (violet) rubric; grey ticks mark chance, a random set of the same size. Lines: 95\% intervals from 2,000 task resamples within each setting.}
    \label{fig:gemini-decisions}
\end{figure*}

\paragraph{Changes in top-ranked outputs.}
We next ask whether the decision changes caused by the output-informed rubric additions also appear when Gemini 4 Argon rates the criteria.
With Gemini's verdicts, adding the output-informed criteria changes the top-scoring output set in 19.9\% of the 201 tasks (40), compared with 24.9\% (50) under the original ratings on the same criteria (Fig.~\ref{fig:gemini-decisions}a). As with the human ratings, most changes resolve output-blind ties: 30 of Gemini's 40 changes, and 29 of the original raters' 50, occur in tasks whose output-blind rubric ties at the top, where the top set changes in 60\% and 58\% of such tasks (b). Reversals stay rare: 1.4\% of output-blind pair orders reverse under Gemini, against 4.7\% (c).
By setting, Gemini finds fewer changes than the original raters in I2V (4 against 11 of 42 tasks) and T2V (10 against 15 of 43), about as many in T2I and I2I, and slightly more in V2V (12 against 9 of 44).
 
\paragraph{Decision frequency versus winner identity.}
Similar rates of change do not mean the same outputs are chosen. Of the 50 tasks whose top set the additions change under the original ratings, Gemini's top set also changes in 15 (30\%), and to the same output set in only 5 (10\%).
Measured against a fixed target, the original raters' top-scoring set under the full rubric, Gemini picks the same set in 44\% of the 201 tasks with the output-blind rubric and in 49\% with the additions, against 24\% and 26\% expected by chance (Fig.~\ref{fig:gemini-decisions}d); most of the gain comes from V2V (45\% to 61\%), while the other settings rise by at most 3 points.
The additions thus change decisions under AI ratings at about four-fifths of the human rate, but mostly not the same decisions. This is the main text's finding that decision effects persist while selection remains imperfect (Sec.~\ref{sec:verification_gap}); Sec.~\ref{app:ai-judge-screening} measures what the mismatch costs in selection.

\subsection{Dimension-specific screening and selection consequences}
\label{app:ai-judge-screening}

\paragraph{Screening definition.}
We evaluate Gemini as a dimension-specific failure screen, which decides for each output and dimension whether the output is defective, rather than judging single criteria as in Sec.~\ref{app:ai-judge-errors}; the reference is the original human ratings under the expanded (OB+OI) rubric.
An output is defective in a dimension when the original raters fail at least one of its criteria in that dimension. Instruction following holds many more criteria per task (median 13), and 88\% of outputs fail at least one, so there, an output is defective when the original raters fail at least 20\% of its instruction-following criteria, and Gemini rejects it when it fails at least 20\% of those it checks.
Gemini screens each output with the output-blind criteria alone, or with them plus the output-informed criteria that the original raters failed on another output of the same task, so each added criterion could have been written without seeing the screened output.
We report balanced accuracy (BA), the mean of the share of defective outputs rejected and the share of non-defective outputs retained (0.5 for random rejection). The expanded screen can gain both from wider failure coverage and from Gemini's ability to verify the added criteria.

\begin{figure*}[t]
    \centering
    \includegraphics[width=0.85\linewidth]{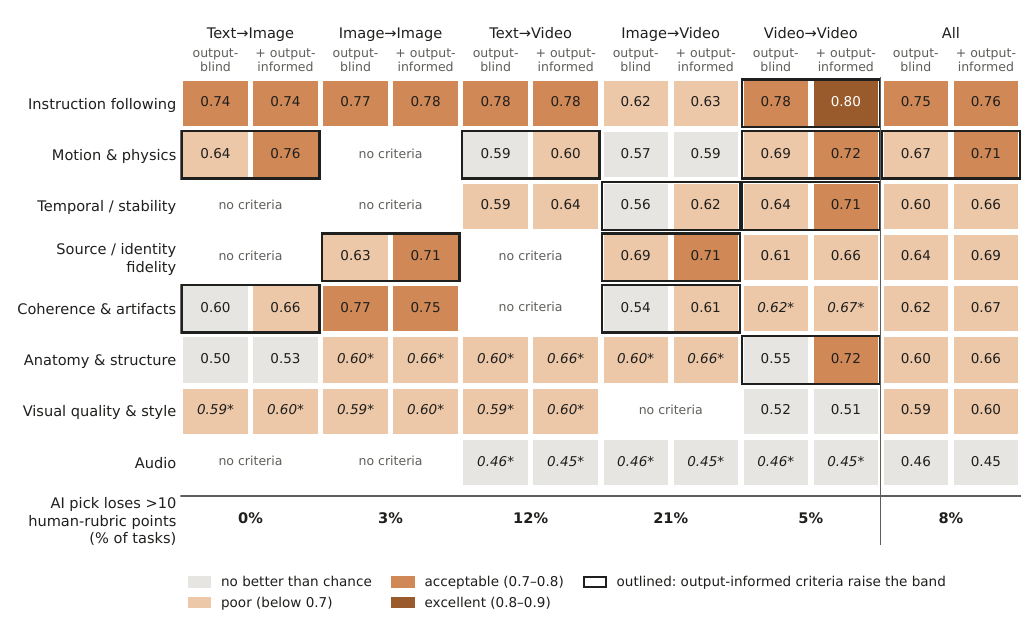}
    \caption{\small \textbf{Gemini~4~Argon as a dimension-specific failure screen}, by setting (columns) and dimension (rows). Each cell has two halves: Gemini with the output-blind criteria only, and with the output-informed criteria added (only those failed on another output of the same task). Number: balanced accuracy against defects rated by the original raters under the full rubric. Colour: grey, no better than chance (the 95\% interval of the difference between the shares of defective and non-defective outputs rejected includes 0); light orange, poor (below 0.7); orange, acceptable (0.7--0.8); dark orange, excellent (0.8--0.9), the usual bands for the area under a ROC curve, which a pass/fail screen's balanced accuracy equals. Outlined: the output-informed criteria raise the cell to a higher band (12 cells; none moves down). * and italics: fewer than 30 defective or non-defective outputs in that setting, so the cell shows the value pooled over settings (10 of the 31 cells). Bottom row: share of the 201 tasks in which Gemini's pick with all criteria has a regret above 10 points (Tab.~\ref{tab:ai-judge-regret}). 606 outputs of 202 tasks; intervals from 2,000 task resamples within each setting.}
    \label{fig:routing_map}
\end{figure*}

\paragraph{Screening gains depend on dimension and setting.}
\textbf{The output-informed criteria make more failures screenable, but only in some dimensions and settings.}
Instruction-following screening reaches a balanced accuracy of 0.74--0.80 in four settings with the expanded rubric, but only 0.63 in I2V (Fig.~\ref{fig:routing_map}).
Pooled over settings, the output-informed criteria raise balanced accuracy in five dimensions, each with a 95\% interval of the gain above zero: motion and physics (0.67 to 0.71), source fidelity (0.64 to 0.69), temporal stability (0.60 to 0.66), anatomy (0.60 to 0.66) and coherence (0.62 to 0.67); of these, only motion and physics reaches the acceptable band. Instruction following changes little (0.75 to 0.76), visual quality and style barely moves (0.59 to 0.60), and audio stays near chance (0.46 to 0.45).
Within settings, some weak screens improve substantially, such as motion and physics in T2I (0.64 to 0.76) and anatomy in V2V (0.55 to 0.72); twelve cells move to a higher band and none to a lower one, although the per-setting intervals are wide.
The additions thus extend the set of failures that can be screened usefully without removing the limits of AI verification.

\paragraph{Consequences for selecting generated outputs.}
To see what AI judge errors cost when choosing among outputs, we score each output with the original ratings on all criteria Gemini rated on every output (output-blind and output-informed; 0--100 points). The reference choice is the best-scoring output of each task. A selector picks the output it scores highest, and its \emph{regret} is the number of points by which the pick scores below the reference choice, averaged over outputs tied for the selector's top; a regret of 0 means the selector picked the best output.
Selecting with Gemini's verdicts, the pick loses on average 2.95 points with the expanded rubric and 3.44 with the output-blind rubric alone, a paired reduction of 0.49 points (95\% CI [0.07, 0.95]; Tab.~\ref{tab:ai-judge-regret}).
The reduction comes from moderate losses: picks losing more than 5 points fall from 28\% to 22\% of tasks (difference 5.5 points [2.0, 9.5]), while picks losing more than 10 points stay about as frequent (9\% and 8\%; difference 0.5 points [$-$2.0, 3.0]). By task setting, the reduction is clear only in V2V (1.74 points [0.45, 3.18]); in I2V the expanded rubric does not lower regret (5.33 to 5.88; OB $-$ OB+OI change: $-$0.55 [$-$1.37, 0.07]).
Large losses differ sharply by setting, from 0\% of tasks in T2I and 3\% in I2I to 5\% in V2V, 12\% in T2V and 21\% in I2V (bottom row of Fig.~\ref{fig:routing_map}).
For comparison, the original raters' own output-blind rubric loses only 0.67 points and never more than 10: letting the AI judge verify the criteria costs more than four times as much as leaving out the output-informed criteria when people verify.

\paragraph{Automating easy checks and routing hard ones to people.}
Gemini's errors are concentrated, so a small human budget goes further when easy decisions stay with the judge and hard ones go to people. Difficulty must be predicted without the task's own human ratings, so we predict it in two ways and evaluate each against those ratings: reviewed checks (a check is one criterion judged on one output) take the human rating, the rest keep Gemini's verdict, and each task's pick is recomputed.

\emph{Check-level difficulty} is the error rate of a check's kind (dimension, criterion origin and Gemini's verdict), estimated on the other four of five task folds. Sending the 20\% of checks of the hardest kinds to people lowers picks with a regret above 10 points (large losses) from 17 to 8 of the 201 tasks (8.5\% to 4.0\%) and mean regret from 2.95 to 2.04; 20\% of random checks give 5.7\%. The hard checks are almost all checks Gemini fails (94\%) and hold half (51\%) of its disagreements with the original ratings.

\emph{Task-level difficulty.} Gemini's own margin between its top two outputs is a weak signal: large losses occur at every margin, and reaching 2.0\% requires reviewing all tasks with a margin of at most 10 points (69\% of checks). Agreement among AI judges works better: in the 192 tasks all four judges rated, Gemini, Claude Opus~5.5 and Muse Wonder pick the same top set in 55 (29\%), with one large loss among them, against 16 in the 137 tasks where they disagree. Reviewing only the tasks where neither other judge shares Gemini's pick (32\% of checks) leaves 4.7\% large losses.

Check-level routing thus achieves a similar reduction with far fewer human ratings, while agreement among AI judges marks tasks that can be left to the judges. All strategies use the same human ratings, so the comparison is fair; the absolute values assume that reviewers agree with the original raters.

\paragraph{Practical use.}
Together, these results show how to apply the dimension-aware screening with targeted human review that the main text recommends (Sec.~\ref{sec:verification_gap}). For screening, use the judge as a first screen for instruction following, where it is acceptable or better in every setting except I2V (0.63), and in the other cells Fig.~\ref{fig:routing_map} marks acceptable; review the outputs it keeps in anatomy, coherence and visual quality, where it misses many failures, and the outputs it rejects on the motion and temporal checks added after viewing (Sec.~\ref{app:ai-judge-errors}); do not use it for audio. For selection, two signals help: agreement among AI judges marks tasks that can be left to the judges, and the kinds of checks Gemini gets wrong, mostly its failures, mark the checks to send to people, whereas reviewing whole close-call tasks helps little. Review matters most in I2V and T2V, where large losses are most frequent.
The regret values are differences in the original raters' rubric scores, not independent preferences; they measure fidelity to the original evaluation procedure, not which output viewers would prefer.

\textit{Note on Table~\ref{tab:ai_screening_main} of the main paper.} For source fidelity, temporal stability and motion, the pooled values printed in Table~\ref{tab:ai_screening_main} and in Sec.~\ref{sec:verification_gap} of the main paper (0.62 to 0.69, 0.58 to 0.64 and 0.62 to 0.65) are those of Qwen3.8-Omni-Flash, another of the four judges compared in Sec.~\ref{app:ai_judge}, not of Gemini~4~Argon; Gemini's values, shown in Fig.~\ref{fig:routing_map} and used throughout this appendix, are 0.64 to 0.69, 0.60 to 0.66 and 0.67 to 0.71, and instruction following is 0.75 to 0.76 for both. \textit{The conclusion is unchanged}: with each of the four judges, the expanded rubric raises pooled balanced accuracy in all three dimensions (by 0.02 to 0.07) and changes instruction following by at most 0.01, and with Gemini each of the three gains has a 95\% interval above zero.

\begin{table}[t]
    \centering
    \resizebox{\columnwidth}{!}{\begin{tabular}{lrrrrrrrcc}
\toprule
Setting & Tasks & \multicolumn{2}{c}{Gemini, OB} & \multicolumn{2}{c}{Gemini, OB+OI} & \multicolumn{2}{c}{Original raters, OB} & \multicolumn{2}{c}{Gemini, OB $-$ OB+OI} \\
& & Regret & $>$10 (\%) & Regret & $>$10 (\%) & Regret & $>$10 (\%) & Regret & $>$10 (points) \\
\midrule
T2I & 40 & 1.77 & 0 & 1.50 & 0 & 0.37 & 0 & +0.27 & +0.0 \\
 &  &  &  &  &  &  &  & \textcolor{brown}{[$-$0.31, 0.93]} & \textcolor{brown}{[0.0, 0.0]} \\
I2I & 32 & 2.94 & 6 & 2.11 & 3 & 0.57 & 0 & +0.82 & +3.1 \\
 &  &  &  &  &  &  &  & \textcolor{brown}{[$-$0.04, 2.25]} & \textcolor{brown}{[0.0, 9.4]} \\
T2V & 43 & 3.44 & 12 & 3.28 & 12 & 1.07 & 0 & +0.17 & +0.0 \\
 &  &  &  &  &  &  &  & \textcolor{brown}{[$-$0.33, 0.66]} & \textcolor{brown}{[0.0, 0.0]} \\
I2V & 42 & 5.33 & 17 & 5.88 & 21 & 0.88 & 0 & $-$0.55 & $-$4.8 \\
 &  &  &  &  &  &  &  & \textcolor{brown}{[$-$1.37, 0.07]} & \textcolor{brown}{[$-$11.9, 0.0]} \\
V2V & 44 & 3.50 & 9 & 1.76 & 5 & 0.42 & 0 & +1.74 & +4.5 \\
 &  &  &  &  &  &  &  & \textcolor{brown}{[0.45, 3.18]} & \textcolor{brown}{[$-$4.5, 13.6]} \\
All & 201 & 3.44 & 9 & 2.95 & 8 & 0.67 & 0 & +0.49 & +0.5 \\
 &  &  &  &  &  &  &  & \textcolor{brown}{[0.07, 0.95]} & \textcolor{brown}{[$-$2.0, 3.0]} \\
\bottomrule
\end{tabular}
}
    \caption{\small \textbf{Selection regret of Gemini~4~Argon, by setting} (201 tasks with output-informed criteria). In each task, every output gets a score (0--100) from the original human ratings on all criteria, and the best-scoring output is the reference choice. \textbf{A selector picks the output it scores highest; its \emph{regret} is how many points the pick scores below the reference choice} (averaged over outputs tied for the selector's top; 0 means it picked the best). Regret: mean over tasks; $>$10: share of tasks (\%) with regret above 10 points. Selectors: Gemini scoring with its own verdicts on the output-blind criteria (OB) or on all criteria (OB+OI), and the original raters with their output-blind rubric. Last two columns: Gemini's OB minus OB+OI value, paired over tasks (positive: the output-informed criteria lower regret). \textcolor{brown}{Brown}: 95\% confidence intervals (2,000 task resamples within each setting).}
    \label{tab:ai-judge-regret}
\end{table}

\section{Additional analyses for RQ3}
\label{app:rq3-extra}

\begin{figure}[t]
  \centering
  \includegraphics[width=0.75\linewidth]{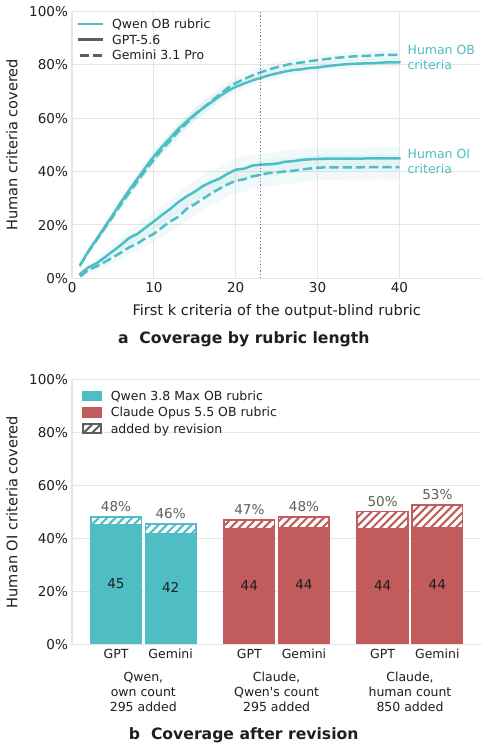}
  \caption{\small \textbf{LLM output-blind (OB) rubrics by rubric length and after revision.} (a) Share of the human OB criteria (top) and the human output-informed (OI) criteria (bottom) covered by the first $k$ criteria of the Qwen~3.8~Max OB rubric. Solid: GPT-5.6 judge; dashed: Gemini~3.1~Pro; dotted: median LLM rubric length (23). (b) Share of human OI criteria covered by the OB rubric (solid, number inside) and after the LLM revises it on seeing the outputs (hatched, total on top); Claude adds as many criteria as Qwen or as the humans added. 199 tasks; 95\% task-bootstrap intervals.}
  \label{fig:llm-anticipation-revision}
\end{figure}

\begin{figure}[th]
  \centering
  \includegraphics[width=0.85\linewidth]{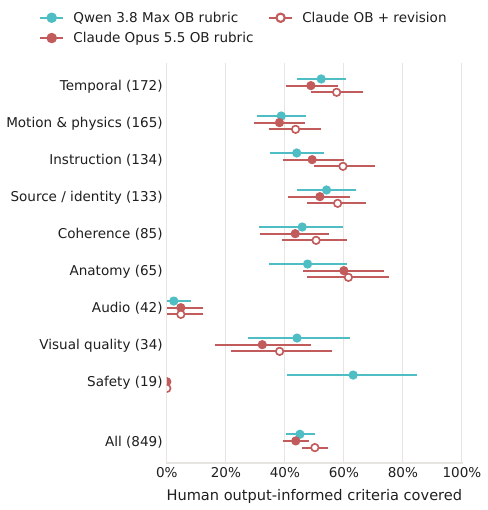}
  \caption{\small \textbf{Coverage of human output-informed (OI) criteria by dimension.} Share of the human OI criteria of each dimension (number in brackets) that an LLM output-blind (OB) rubric covers, judged by GPT-5.6: Qwen~3.8~Max (teal), Claude~Opus~5.5 (red), and Claude after revising its rubric on seeing the outputs (hollow red). 199 tasks; 95\% task-bootstrap intervals.}
  \label{fig:llm-coverage-dimension}
\end{figure}

Sec.~\ref{sec:rq3} found that strong LLMs writing output-blind (OB) rubrics cover fewer than half of the human output-informed (OI) additions. Four further analyses support this reading. First, the result does not depend on the coverage judge. The two judges agree on whether a human criterion is covered ($\kappa = 0.74$), and the stricter novelty test of Sec.~\ref{sec:rq1}, which counts an addition only when the majority of three LLM judges finds the same check in the rubric, finds it for only 21.2\% [17.8, 24.6] of the additions in the Qwen rubric and 21.9\% [18.6, 25.2] in the Claude rubric (16.0\% and 17.9\% when GPT-5.6 and Gemini~3.1~Pro, which wrote neither rubric, must both find it). Second, the gap is not confined to one kind of requirement (Fig.~\ref{fig:llm-coverage-dimension}). Under the GPT-5.6 coverage judge, each OB rubric covers fewer than half of the additions in most of the nine evaluation dimensions, at most 70\% in any, and almost none of the audio additions (2--10\%). Third, rubric length explains little of the gap. Within its first 23 criteria, the median LLM rubric length, Qwen's rubric covers 42.6\% of the additions (38.8\% with Gemini~3.1~Pro), against 45.2\% (41.9\%) in full (Fig.~\ref{fig:llm-anticipation-revision}a). Claude, asked after viewing the outputs to add as many criteria as the annotators did, reaches only 50--53\% (Fig.~\ref{fig:llm-anticipation-revision}b). Fourth, the expansion results of Fig.~\ref{fig:llm_anticipation_and_decisions}b and c are consistent with what the added criteria detect. Claude's OB and OI additions share the writer and differ only in whether the outputs were shown. Rated by Gemini~4~Argon, the OB additions fail 31.6\% [29.8, 33.4] of criterion--output judgments and separate the three outputs in 43.3\% [40.0, 46.6] of criteria, against 41.8\% [40.0, 43.7] and 67.3\% [64.2, 70.4] for the OI additions.

\section{Additional analyses for RQ4}
\label{app:rq4-extra}

\begin{figure}[th]
  \centering
  \includegraphics[width=0.85\linewidth]{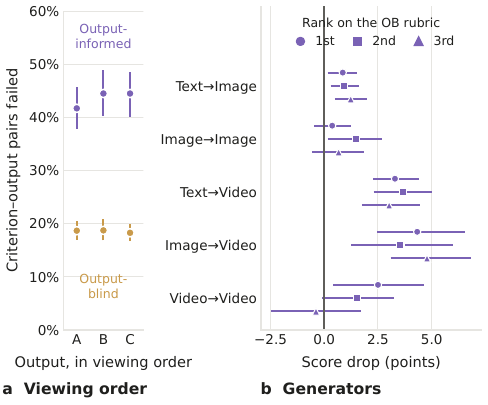}
  \caption{\small \textbf{Do output-informed (OI) criteria penalize outputs unevenly?} (a) Share of criterion--output judgments failed at each tab position, A to C, for output-blind (OB, yellow) and OI (violet) criteria; $p = 0.13$ for an OI excess that differs by position. (b) Each generator's mean score drop when the OI criteria are added; markers give its rank on the OB rubric within the setting (generators in Table~\ref{tab:generators}). 95\% task-bootstrap intervals.}
  \label{fig:bias-diagnostics}
\end{figure}

The matched OB reference of Sec.~\ref{sec:rq4} takes the OB criteria that A or B fails in the tasks that contribute OI criteria (1,303 criteria in 172 tasks) and reweights them by direct standardization, so that within each setting each of the nine evaluation dimensions carries its weight among the OI criteria. The comparison does not depend on this reweighting: without it, C fails 45.4\% [40.5, 49.9] of these OB criteria, against 44.8\% of the OI criteria ($-0.6$ points [$-6.5$, $+5.7$]; with it, $+2.0$ [$-4.7$, $+9.2$]). Nor does it depend on which output is held out: holding out A or B gives $-4.4$ [$-10.6$, $+2.0$] and $+4.6$ [$-1.4$, $+11.3$] points against the matched reference, and $+1.6$ [$-3.1$, $+7.2$] pooled over the three folds. In these two folds a criterion is attributed to an output that fails it, since only for C does the tab order ensure that the criterion was written before the held-out output was seen. Two checks address bias (Fig.~\ref{fig:bias-diagnostics}). \emph{Viewing order} (a): OI criteria fail 41.7\% of criterion--output judgments at A and 44.5\% at B and C, against 18.7\%, 18.8\% and 18.3\% for OB criteria. Relative to A, the odds ratios for the OI excess are 1.22 [0.99, 1.52] at B and 1.21 [0.97, 1.52] at C (joint $p = 0.13$), a small, non-significant rise. \emph{Generators} (b): adding the OI criteria lowers each generator's mean task score by at most 4.8 points (Grok Imagine Video in video-to-video gains 0.4). Within a setting the drops differ by at most 1.3 points, except in video-to-video (2.5, 1.5 and $-0.4$ points for Gemini Omni Flash, HappyHorse and Grok Imagine Video), and they do not follow the OB ranking: the OB leader loses least in text-to-image and image-to-image, and most in video-to-video. \emph{Leader} (Fig.~\ref{fig:transfer_and_bias}b): about half of the $+8.1$-point shift toward the OB leader comes from tasks whose OB rubric ties at the top, where the two sets' random levels already differ (17.7\% and 12.6\%). At a sole leader the shift is $+3.9$ points [$-3.4$, $+9.9$], and both sets fail the leader less often than at random (19.5\% and 15.6\%, against 24.7\% and 27.4\%).

\section{Independent human preference study}
\label{app:rq5-extra}

This section gives the design of the preference study of Sec.~\ref{sec:preference_gap}, the annotators' agreement, and the analyses behind each statement there.
OB is the output-blind rubric, OB+OI the expanded rubric (output-blind plus output-informed criteria), and OI the output-informed criteria alone.
Unless stated otherwise, the label of a pair is the majority choice of the three annotators (A1--A3), criterion verdicts (also called ratings) are those of the original raters, and brackets give 95\% intervals from 2{,}000 resamples of tasks within each task-setting. Two further annotators also labelled all 300 pairs; Fig.~\ref{fig:overview} shows all five for its illustrative examples, and the analyses use the three annotators with prior experience rating AI-generated media.

\subsection{Task sampling and protocol}
\label{app:rq5-design}

The study covers 100 tasks and all three output pairs of each, 300 pairs in all (Tab.~\ref{tab:rq5-sampling}).
Seventy-five tasks are every task in which OB and OB+OI order at least one pair differently; they include all 51 tasks whose top-scoring output changes when the additions are scored (Sec.~\ref{sec:rq2}).
The other 25 are controls in which the two rubrics order every pair the same way, drawn at random (seed 0) and each added to the setting with the fewest tasks so far.
Of the 300 pairs, 58 are tied by OB and ordered by OB+OI, 23 are ordered by both in opposite directions, 22 are ordered by OB and tied by OB+OI, 183 are ordered the same way by both, and 14 are tied by both.

Annotators saw the prompt, the source image or video where one exists, and the two outputs, with no rubric, criteria, scores or model names.
Output files were renamed to random identifiers, tasks were shown under random identifiers in a random order, and within a task each output was the first-listed output in exactly one of its two pairs.
Annotators chose one of the two outputs in answer to ``\textit{Which output is better overall for this request?}''. They were asked to pick the output they would rather receive, without a checklist, and to play videos with sound.
Each annotator chose the first-listed output in 46--52\% of pairs (binomial $p \geq 0.22$), so none shows a positional preference.

\begin{table*}[t]
\centering
\footnotesize
\resizebox{\textwidth}{!}{\begin{tabular}{lrrrrrrrrr}
\toprule
Setting & Tasks & Deciding & Control & Pairs & OB tie, OB+OI orders & OB+OI reverses & OB+OI ties & Same order & Tied in both \\
\midrule
Text$\to$Image & 19 & 15 & 4 & 57 & 10 & 1 & 7 & 36 & 3 \\
Image$\to$Image & 19 & 9 & 10 & 57 & 7 & 7 & 0 & 39 & 4 \\
Text$\to$Video & 24 & 24 & 0 & 72 & 19 & 9 & 6 & 37 & 1 \\
Image$\to$Video & 19 & 15 & 4 & 57 & 13 & 4 & 2 & 33 & 5 \\
Video$\to$Video & 19 & 12 & 7 & 57 & 9 & 2 & 7 & 38 & 1 \\
\midrule
All & 100 & 75 & 25 & 300 & 58 & 23 & 22 & 183 & 14 \\
\bottomrule
\end{tabular}
}
\caption{\small \textbf{Tasks and output pairs of the preference study, by setting}. Deciding tasks: OB and OB+OI order at least one of the task's three pairs differently. Control tasks: the two rubrics order every pair the same way. Pair columns: OB ties the pair and OB+OI orders it; OB+OI reverses the OB order; OB+OI ties a pair OB orders; both rubrics order it the same way; both tie it.}
\label{tab:rq5-sampling}
\end{table*}

\subsection{Agreement and label quality}
\label{app:rq5-agreement}

Two annotators choose the same output in 65.8\% [61.8, 69.8] of pairs on average, against 50\% by chance, and all three agree on 48.7\% (in Tab.~\ref{tab:rq5-agreement}), a modest chance-corrected agreement (Krippendorff's $\alpha = 0.32$).
This reflects how close many of the compared outputs are rather than unreliable annotators. Because 75 of the 100 tasks were chosen where the two rubrics disagree on some pair, the 300 study pairs form a disagreement-enriched sample with closer outputs than the corpus as a whole: 211 of them (70\%) lie within 10 points of each other on the output-blind rubric, against 59\% of all 777 (259 tasks $\times$3 pairs) corpus pairs. Agreement rises with that gap, from 60\% of pairs the rubric ties to 83\% of pairs it separates by more than 20 points.
The majority (human) label also tracks the rubrics (see Tab.~\ref{tab:rq5-calibration}): grouping pairs by the score gap a rubric assigns, agreement between that rubric and the label rises from 50\% where it ties the two outputs, which a tie earns by definition, to 87\% where it separates them by more than 20 points, for both rubrics.
OB+OI halves the ties (72 to 36 pairs) and moves them into decisions with a small gap, where agreement is 64\%.
Label noise pulls the preference-based estimates of Sec.~\ref{sec:preference_gap} toward chance, so their differences from chance are, if anything, understated.


\begin{table}[t]
\centering
\footnotesize
\resizebox{\columnwidth}{!}{\begin{tabular}{lrccc}
\toprule
Annotators & Pairs & Agreement & All agree & Krippendorff's $\alpha$ \\
\midrule
A1, A2, A3 & 300 & 65.8 [61.8, 69.8] & 48.7 & 0.32 [0.23, 0.39] \\
\midrule
A1, A2 & 300 & 66.7 [61.0, 72.0] & -- & 0.33 [0.22, 0.44] \\
A1, A3 & 300 & 61.0 [55.3, 66.7] & -- & 0.22 [0.11, 0.33] \\
A2, A3 & 300 & 69.7 [63.3, 75.7] & -- & 0.39 [0.27, 0.51] \\
\bottomrule
\end{tabular}
}
\caption{\small \textbf{Agreement among the three annotators on the 300 forced choices}. Agreement: share of pairs on which two annotators choose the same output, averaged over the annotator pairs for the panel; all agree: share on which all three choose the same output. Chance agreement is 50\%.}
\label{tab:rq5-agreement}
\end{table}

\begin{table}[t]
\centering
\footnotesize
\resizebox{\columnwidth}{!}{\begin{tabular}{lrcrc}
\toprule
Score gap (points) & OB pairs & OB agreement & OB+OI pairs & OB+OI agreement \\
\midrule
Tie & 72 & 50.0 & 36 & 50.0 \\
0–5 & 67 & 56.7 [44.1, 69.1] & 83 & 63.9 [55.3, 72.3] \\
5–10 & 72 & 73.6 [62.7, 84.7] & 91 & 71.4 [61.4, 80.7] \\
10–20 & 58 & 82.8 [72.4, 92.5] & 51 & 74.5 [61.2, 86.0] \\
Over 20 & 31 & 87.1 [75.9, 96.9] & 39 & 87.2 [75.0, 97.4] \\
\bottomrule
\end{tabular}
}
\caption{\small Agreement of each rubric (output-blind OB and expanded OB+OI) with the majority label, by the score gap the rubric assigns to the two outputs (weighted pass score, points out of 100). A tie scores one half by definition.}
\label{tab:rq5-calibration}
\end{table}

\subsection{What preference rewards}
\label{app:rq5-weights}

\begin{table}[t]
\centering
\footnotesize
\resizebox{\columnwidth}{!}{\begin{tabular}{lcc}
\toprule
Dimension & Output-blind & Output-informed \\
\midrule
Instruction following & 65.6 [61.8, 73.9] (199) & 69.3 [53.3, 88.9] (53) \\
Coherence \& artifacts & 62.9 [38.5, 92.6] (30) & 66.5 [49.5, 86.4] (38) \\
Anatomy \& structure & 58.0 [38.4, 84.1] (46) & 65.6 [45.2, 82.5] (38) \\
Motion \& physics & 66.3 [57.9, 78.7] (74) & 54.8 [46.1, 67.3] (87) \\
Temporal stability & 54.1 [29.4, 78.8] (51) & 55.8 [45.5, 66.1] (92) \\
Source fidelity & 47.7 [35.1, 60.0] (59) & 52.1 [36.6, 68.8] (62) \\
Audio, visual quality, unlabeled & 69.2 [32.2, 91.9] (22) & 55.4 [39.4, 77.2] (47) \\
\midrule
Pairs & \multicolumn{2}{c}{300} \\
\bottomrule
\end{tabular}
}
\caption{\small \textbf{Dimension weights by criterion origin, all settings.} The chance that the human panel chooses the output passing one more criterion of the dimension when the two outputs pass equally many criteria of every other kind, fitted separately for output-blind (OB) and output-informed (OI) criteria in one logistic regression with no intercept. \textit{Parentheses}: pairs in which the outputs differ in that dimension and origin. \textit{Square brackets}: 95\% intervals from 2k resamples of tasks within each setting.}
\label{tab:rq5-origin}
\end{table}

For each pair and each evaluation dimension, we count the criteria of that dimension that the first-listed output passes and the second fails, minus the reverse, and fit one logistic regression of whether the first-listed output was chosen on all counts at once.
The model has no intercept, because which output is listed first is arbitrary, and is fitted by Newton's method; intervals refit it on each task resample.
A coefficient is reported as \textit{the probability that the output passing one more criterion of that dimension is chosen when the two outputs pass equally many criteria of every other dimension}.
Pairs that no criterion separates do not inform the fit.
Audio, visual quality and unlabeled criteria are pooled because each separates too few pairs on its own.

Fig.~\ref{fig:rq5_weights} pools the two origins and compares each weight with the share of pairs, among those differing in the dimension, in which the output passing more of its criteria is chosen.
The weights with the other dimensions held fixed are lower, because an output that passes more criteria of one dimension tends to pass more of the others, so the share alone credits a dimension with part of the others' weight.
Holding the others fixed, instruction following carries 65\% [61, 72], coherence and artifacts 65\% [53, 80], anatomy 62\% [52, 74], motion 59\% [53, 67], temporal stability 54\% [43, 66] and source fidelity 50\% [42, 58]; the pooled last row carries 60\% [46, 76].
The pattern does not depend on the regression: among pairs that differ in a dimension, the output passing more of its criteria is chosen in 75\% of pairs for instruction following but 58\% for temporal stability and 52\% for source fidelity (open circles in Fig.~\ref{fig:rq5_weights}).

The small dots in Fig.~\ref{fig:rq5_weights} give each dimension's weight fitted separately for output-blind and output-informed criteria; Tab.~\ref{tab:rq5-origin} lists them with their intervals.
The two origins' intervals overlap in every dimension (source fidelity 48\% and 52\%, temporal stability 54\% and 56\%, instruction following 66\% and 69\%); among the named dimensions the largest gap is motion (66\% output-blind, 55\% output-informed).

Source fidelity can separate outputs only in settings with a source asset, and temporal stability only in video.
Fitting the model within those settings gives the same picture (Tab.~\ref{tab:rq5-subsets}): in the three source settings, source fidelity carries 50\% [42, 60] against 66\% [60, 79] for instruction following; in the three video settings, temporal stability carries 55\% [46, 65].

\begin{table}[t]
\centering
\footnotesize
\resizebox{\columnwidth}{!}{\begin{tabular}{lcc}
\toprule
Dimension & Source settings & Video settings \\
 & (I$\to$I, I$\to$V, V$\to$V) & (T$\to$V, I$\to$V, V$\to$V) \\
\midrule
Instruction following & 65.9 [60.0, 78.6] (107) & 62.8 [57.6, 72.3] (122) \\
Coherence \& artifacts & 59.2 [43.3, 79.3] (48) & 46.4 [24.3, 74.7] (25) \\
Anatomy \& structure & 70.3 [53.6, 86.4] (51) & 69.8 [45.2, 91.6] (34) \\
Motion \& physics & 66.9 [58.6, 80.2] (50) & 57.7 [52.5, 65.9] (97) \\
Temporal stability & 51.0 [33.5, 68.0] (69) & 55.0 [45.8, 65.1] (113) \\
Source fidelity & 50.3 [42.0, 59.7] (96) & 48.5 [38.2, 59.6] (64) \\
Audio, visual quality, unlabeled & 47.5 [23.0, 72.6] (40) & 63.1 [50.1, 79.6] (56) \\
\midrule
Pairs & 171 & 186 \\
\bottomrule
\end{tabular}
}
\caption{\small \textbf{Dimension weights within the settings with a source asset and within the video settings}, both origins pooled: the chance that the output passing one more criterion of the dimension is chosen when the outputs are otherwise equal. Parentheses: pairs in which the outputs differ in the dimension. Square brackets: 95\% intervals.}
\label{tab:rq5-subsets}
\end{table}

\subsection{Failures judged unacceptable one at a time}
\label{app:rq5-severity}

For each criterion sampled in the ``consequence study'' (Sec.~\ref{sec:rq1}), annotators gave a majority answer to how much it would matter if an output failed only that criterion.
Tab. ~\ref{tab:rq5-severity} joins those answers to the criterion--pair cases in which the criterion separates a preference pair; a separating criterion always separates two of its task's three pairs, so each criterion gives two cases.
Of the 64 sampled output-informed criteria in source fidelity or temporal stability, 49 (77\%) were judged to make an output unacceptable; where one of these 49 separates a pair, the panel prefers the output that passes it in 42 of 98 cases.
For output-informed instruction-following criteria judged ``unacceptable'', the panel prefers the passing output in 27 of 36 cases.
Output-blind criteria show the same split (source fidelity and temporal stability 24 of 48, instruction following 116 of 164), so the gap follows the dimension, not the origin.
\textit{The consequence-study annotators are not the preference annotators, and 
they judged the criteria without seeing an output}.


\begin{table*}[t]
\centering
\footnotesize
\resizebox{\textwidth}{!}{\begin{tabular}{llrcc}
\toprule
Criteria & Dimensions & Rated & Rated unacceptable & Preferred output passes, when unacceptable \\
\midrule
Output-blind & Source fidelity and temporal stability & 24 & 24 of 24 (100\%) & 24 of 48 (50\%) \\
 & Instruction following & 89 & 82 of 89 (92\%) & 116 of 164 (71\%) \\
 & Other dimensions & 40 & 27 of 40 (68\%) & 40 of 54 (74\%) \\
\midrule
Output-informed & Source fidelity and temporal stability & 64 & 49 of 64 (77\%) & 42 of 98 (43\%) \\
 & Instruction following & 20 & 18 of 20 (90\%) & 27 of 36 (75\%) \\
 & Other dimensions & 75 & 40 of 75 (53\%) & 56 of 80 (70\%) \\
\bottomrule
\end{tabular}
}
\caption{\small \textbf{Criteria judged unacceptable on their own and the human panel's choice when they separate a pair.} \textbf{Rated}: criteria that separate at least one preference pair and were rated in the consequence study (Sec.~\ref{sec:rq1}). \textbf{Rated unacceptable}: majority answer that failing only this criterion would make the output unacceptable. \textbf{Preferred output passes}: of the cases in which a criterion rated unacceptable separates a pair, those in which the panel chooses the output that passes it.}
\label{tab:rq5-severity}
\end{table*}

\subsection{Decision outcome}
\label{app:rq5-decisions}

Every pair falls into exactly one of the five modes in the upper part of Tab.~\ref{tab:rq5-modes}, so the effects, weighted by each mode's share of pairs, sum to the overall difference.
Where OB ties a pair and OB+OI separates it, agreement with the label rises from 50\% (a tie earns half credit) to 67.2\% (+17.2 points [+3.6, +29.4]).
Where OB+OI reverses an OB order (23 pairs) or cancels it into a tie (22 pairs), agreement falls, and overall the two rubrics agree with the label about as often (67.3\% and 69.3\%; +2.0 [$-2.7$, +7.2]).
The 146 pairs on which all three annotators agree are also the easier pairs (OB agrees with them on 76.4\%): there, separated ties go to the preferred output in 15 of 24 (+12.5 [$-8.3$, +33.3]), reversals and cancellations cost more ($-40$ and $-30$ points, 10 pairs each), and the overall difference is $-2.7$ [$-9.0$, +3.1].

\begin{figure}[t]
\centering
\includegraphics[width=0.85\linewidth]{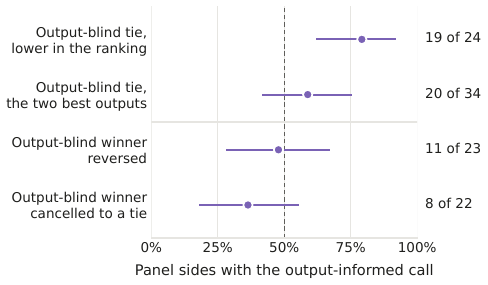}
\caption{\small \textbf{How often the preference panel sides with the output-informed call, by kind of changed pair}: an OB tie broken lower in the OB ranking or between the task's two best outputs, an OB winner reversed, and an OB winner cancelled into a tie. For a cancellation, the panel sides with the call when it chooses the output OB ranked lower. \textit{Numbers at right}: pairs in which the panel sides with the call, of all such pairs. Bars: 95\% intervals; dashed line: 50\%.}
\label{fig:rq5-tie-breaks}
\end{figure}

Fig.~\ref{fig:rq5-tie-breaks} splits the changed pairs.
Broken ties go to the preferred output in 19 of 24 pairs when the tie lies below the top of the OB ranking, and in 20 of 34 when it lies between the task's two best outputs.
In conflicts, the panel chooses the output OB ranked lower in 11 of 23 reversals and 8 of 22 cancellations.
In 31 of the 45 conflicts the OB winner's lead rests on instruction following, the dimension preference counts most (Fig.~\ref{fig:rq5_weights}), and the panel keeps the OB winner in 19 of these 31 (26 of all 45).
Tab.~\ref{tab:rq5-conflicts} lists the conflicts by the dimension of the deciding output-informed criteria; with 1 to 11 conflicts per dimension, we draw no conclusion from it.
Consulting the additions only where OB ties, a rule we formulated after seeing these pairs, agrees with the label on 70.7\% of pairs (+3.3 [+0.8, +6.0]; last row of Tab.~\ref{tab:rq5-modes}).


\begin{table*}[t]
\centering
\footnotesize
\begin{tabular}{lrrrcrc}
\toprule
 & \multicolumn{4}{c}{Majority of three (300 pairs)} & \multicolumn{2}{c}{Unanimous (146 pairs)} \\
\cmidrule(lr){2-5}\cmidrule(lr){6-7}
Mode & Pairs & Before & After & Effect & Pairs & Effect \\
\midrule
OB tie separated & 58 & 50.0 & 67.2 & $+17.2$ [$+3.6$, $+29.4$] & 24 & $+12.5$ [$-8.3$, $+33.3$] \\
OB tie left tied & 14 & 50.0 & 50.0 & 0.0 & 5 & 0.0 \\
OB order unchanged & 183 & 76.5 & 76.5 & 0.0 & 97 & 0.0 \\
OB order reversed & 23 & 52.2 & 47.8 & $-4.3$ [$-50.0$, $+36.4$] & 10 & $-40.0$ [$-100.0$, $+33.3$] \\
OB order cancelled to a tie & 22 & 63.6 & 50.0 & $-13.6$ [$-34.6$, $+10.0$] & 10 & $-30.0$ [$-50.0$, $+0.0$] \\
\midrule
All pairs, expanded rubric & 300 & 67.3 & 69.3 & $+2.0$ [$-2.7$, $+7.2$] & 146 & $-2.7$ [$-9.0$, $+3.1$] \\
All pairs, additions only at OB ties & 300 & 67.3 & 70.7 & $+3.3$ [$+0.8$, $+6.0$] & 146 & $+2.1$ [$-1.1$, $+5.0$] \\
\bottomrule
\end{tabular}

\caption{\small \textbf{What the output-informed criteria change, by mode}. \textbf{Before and after}: agreement of the mentioned rubric with the majority human label without and with the additions (a tie counts one half). \textbf{Effect}: after minus before, in points. \textbf{Left}: majority label, all 300 pairs; \textbf{right}: the pairs on which all three annotators agree. \textbf{Last row}: OB decides and OB+OI is consulted only where OB ties, a rule formulated after inspecting these pairs.}
\label{tab:rq5-modes}
\end{table*}

\begin{table}[t]
\centering
\footnotesize
\resizebox{\columnwidth}{!}{\begin{tabular}{lrc}
\toprule
Dimension of deciding OI criteria & Conflicts & OB winner kept \\
\midrule
Source fidelity & 11 & 8 of 11 (73\%) \\
Anatomy \& structure & 5 & 4 of 5 (80\%) \\
Several dimensions & 10 & 8 of 10 (80\%) \\
Motion \& physics & 9 & 3 of 9 (33\%) \\
Temporal stability & 6 & 2 of 6 (33\%) \\
Instruction following & 3 & 1 of 3 (33\%) \\
Coherence \& artifacts & 1 & 0 of 1 (0\%) \\
\midrule
All & 45 & 26 of 45 (58\%) \\
\bottomrule
\end{tabular}
}
\caption{\small Conflicts (OB+OI reverses or cancels an OB order, 45 pairs) by the dimension that carries most weight among the output-informed criteria deciding them, and how often the panel keeps the OB winner.}
\label{tab:rq5-conflicts}
\end{table}

\subsection{By task setting}
\label{app:rq5-settings}


Tab.~\ref{tab:rq5-settings} compares the two rubrics (OB and OB+OI) within each task setting.
The difference in agreement ranges from $-3.5$ points in video-to-video to $+7.9$ in image-to-video, and no interval excludes zero; with 19 to 24 tasks per setting, we make no claim about any single setting.
The difference has two parts: OB ties that OB+OI breaks, and conflicts, in which OB+OI reverses an OB order or cancels it into a tie.
The broken ties go to the preferred output in every setting, from 10 of 19 pairs in T$\to$V to 8 of 10 in T$\to$I, so \textbf{consulting the additions only at OB ties loses no pairs in any setting} ($+0.7$ to $+5.3$ points), although only the pooled interval excludes zero.
Most of the spread comes from the conflicts: the panel keeps the OB winner in 8 of 21 conflicts in T$\to$V and I$\to$V, but in 18 of 24 in the other three settings.
In the two editing settings (I$\to$I, V$\to$V), 11 of their 16 conflicts are decided mainly by source-fidelity criteria, the dimension that preference counts least (Fig.~\ref{fig:rq5_weights}), and the panel keeps the OB winner in 8 of these 11.
In V$\to$V, the broken ties alone would raise agreement by 4.4 points (7 of 9 go to the preferred output), but the conflicts, where the panel keeps the OB winner in 8 of 9, lower it by 7.9, giving $-3.5$.
These conflict counts are small (6 to 15 per setting).

\begin{table*}[th]
\centering
\footnotesize
\resizebox{0.88\textwidth}{!}{\begin{tabular}{lrrrccccc}
\toprule
 & & & & & \multicolumn{2}{c}{OB ties that OB+OI breaks} & \multicolumn{2}{c}{Conflicts} \\
\cmidrule(lr){6-7}\cmidrule(lr){8-9}
Setting & Tasks & OB & OB+OI & Effect & Preferred & Additions only & OB winner & Source fidelity: \\
 &  &  &  &  & wins & at OB ties & kept & OB winner kept \\
\midrule
Text$\to$Image & 19 & 74.6 & 75.4 & $+0.9$ [$-8.8$, $+8.8$] & 8 of 10 & $+5.3$ [$+0.0$, $+10.5$] & 6 of 8 & -- \\
Image$\to$Image & 19 & 71.1 & 71.9 & $+0.9$ [$-12.3$, $+14.0$] & 5 of 7 & $+2.6$ [$-2.6$, $+9.6$] & 4 of 7 & 4 of 6 \\
Text$\to$Video & 24 & 65.3 & 68.8 & $+3.5$ [$-6.2$, $+14.6$] & 10 of 19 & $+0.7$ [$-5.6$, $+6.9$] & 6 of 15 & -- \\
Image$\to$Video & 19 & 59.6 & 67.5 & $+7.9$ [$-1.8$, $+17.5$] & 9 of 13 & $+4.4$ [$-0.9$, $+9.6$] & 2 of 6 & -- \\
Video$\to$Video & 19 & 66.7 & 63.2 & $-3.5$ [$-13.2$, $+5.3$] & 7 of 9 & $+4.4$ [$-0.9$, $+8.8$] & 8 of 9 & 4 of 5 \\
\midrule
All & 100 & 67.3 & 69.3 & $+2.0$ [$-2.7$, $+7.2$] & 39 of 58 & $+3.3$ [$+0.8$, $+6.0$] & 26 of 45 & 8 of 11 \\
\bottomrule
\end{tabular}
}
\caption{\textbf{The two rubrics by setting, and where the difference comes from.} OB, OB+OI: agreement with the majority label (a tie counts one half). \textbf{Effect}: OB+OI minus OB, in points. \textbf{OB ties that OB+OI breaks}: pairs where the label picks the output OB+OI ranks higher, and the effect of consulting OB+OI only at OB ties (a rule formulated after inspecting these pairs). \textbf{Conflicts}: OB orders that OB+OI reverses or cancels; pairs where the label keeps the OB winner, overall and when the deciding output-informed criteria are mostly source fidelity (dash: none). Intervals: 95\%, 2,000 resamples of tasks within each setting.}
\label{tab:rq5-settings}
\end{table*}

\subsection{Held-out preference study}
\label{app:rq5-heldout}

\paragraph{What the held-out study adds.}
The main preference study in Sec.~\ref{sec:preference_gap} evaluates the same generations
from which the output-informed criteria were discovered,
using the original human criterion ratings.
We therefore conduct a held-out study in which the
discovered criteria are fixed before generating new
candidates, including candidates from a previously
unseen generator. Unlike the main study, all criterion
verdicts are provided by Gemini~4~Argon
(Sec.~\ref{sec:verification_gap}), reflecting an
automated screening setting. Independent human
annotators provide rubric-blind pairwise preferences.

\paragraph{Setup.}
We use the 50 text-to-image (T$\to$I)  and image-to-image (I$\to$I) 
tasks with output-informed criteria failed by output A or B, which were written before C was seen, and fix the rubric in advance: the original output-blind criteria, these output-informed criteria, and the original weights and score.
We restrict the study to the two image settings because image pairs are compared without playback and Gemini~4~Argon agrees with the original raters most closely on these two settings ($\rho = 0.56$ and $0.58$, against 0.41--0.55 for the video settings; Fig.~\ref{fig:gemini-human-agreement}a).
For each task we generate four new candidates, two from the task's generator C and two from FLUX-3, which produced none of the original outputs.
Gemini~4~Argon rates every criterion on every candidate (Sec.~\ref{sec:verification_gap}).
It is not more lenient with generator C, which shares its family, than with FLUX-3: it fails 14\% of criteria on C's candidates and 12\% on FLUX-3's, and agrees with a second AI judge, Claude~Opus~5.5, on 91\% and 92\% of its verdicts.
Only pairs on which the output-blind (OB) and expanded (OB+OI) selectors disagree can tell the two apart, so we annotate every pair on which they disagree under the AI judge (Gemini~4~Argon) and any of two scoring rules fixed in advance: the weighted pass score and the strict filter (Sec.~\ref{app:scoring_rules}); this gives 77 pairs in 31 tasks (out of 300 candidate pairs).
Sampling under more than one rule lets us check whether the tie-break result survives a change in how the criterion verdicts are combined.
We report the two rules with Gemini's verdicts: the weighted pass score, as in the main study, and the strict filter, which rejects any candidate failing an output-informed criterion and lets the OB score decide among the rest.
Under the weighted pass score, 32 of the 77 pairs decide the comparison (17 OB ties that the additions separate and 15 OB orders that they cancel), and the other 45 credit both selectors equally, so sampling with Gemini and the weighted score alone would give the same results.
Three annotators rated every pair with the protocol of Sec.~\ref{app:rq5-design}, images only (mean pairwise agreement 70.6\%, against 50\% by chance and 65.8\% in the main study; Krippendorff's $\alpha = 0.41$; all three choose the same candidate in 43 of 77 pairs), and the majority of the three is the label; intervals resample tasks within setting, and $p$ is a one-sided binomial test against 50\%.

\begin{table}[ht]
\centering
\resizebox{\linewidth}{!}{\begin{tabular}{llcccc}
\toprule
Criterion verdicts & Scoring rule & Ties broken & Majority prefers Pick & 95\% CI & $p$ \\
(T$\to$I, I$\to$I) &  &  &  &  &  \\
\midrule
Main study: & Weighted score & 15 & 12 (80\%) & [54, 100] & 0.02 \\
human raters & Strict filter & 9 & 8 (89\%) & [62, 100] & 0.02 \\
\midrule
Held-out: & Weighted score & 17 & 15 (88\%) & [73, 100] & 0.001 \\
Gemini 4 Argon & Strict filter & 10 & 10 (100\%) & -- & 0.001 \\
\bottomrule
\end{tabular}
}
\caption{\textbf{Tie-breaks under the weighted pass score and the strict filter}: pairs the OB score ties and the expanded (OB+OI) score separates, and how often the majority-of-three prefers the expanded rubric pick. Main study Sec ~\ref{sec:preference_gap}: original human ratings on its T$\to$I  and I$\to$I pairs, with the OI criteria restricted to those failed by A or B, as in the held-out study. Held-out study: Gemini~4~Argon's ratings on the 77 annotated pairs (31 tasks).  Intervals resample tasks within setting (none shown: every resample gives 100\%); $p$ is a one-sided binomial test against 50\%.}
\label{tab:heldout-tie-breaks}
\end{table}

\paragraph{Results.}
The held-out study gives preliminary evidence that the tie-breaking value of the output-informed criteria carries over to new generations (Tab.~\ref{tab:heldout-tie-breaks}).
When the output-blind rubric ties two candidates and the additions pick one, the majority of the three annotators prefers that pick in 15 of 17 pairs under the weighted pass score (88\%, 95\% CI [73, 100]; $p = 0.001$; 12 to 14 for each annotator alone). The result survives a change of rule: under the strict filter, the majority prefers the pick in 10 of 10 tie-breaks, although these are a subset of the 17.
The main study, restricted to the same two settings and the same frozen criteria, gives the same picture with the original human ratings: 12 of 15 and 8 of 9.

As in the main study (Sec.~\ref{app:rq5-decisions}), \textit{the additions help where the output-blind rubric is silent, not where it has already decided}: in conflicts, the majority sides with the output-informed call in only 5 of 15 cancellations and 8 of 22 strict-filter reversals (main study: 8 of 22 and 11 of 23).
Across all 77 pairs, the expanded selector agrees with the majority on 4 more pairs than the output-blind selector (95\% CI [$-2$, +10]), so there is no clear overall gain, whereas consulting the additions only where the output-blind rubric ties gains 6.5 pairs ([+2, +12]).

\paragraph{Scope.} Two limits apply. First, the study covers only the two image settings. In the main preference study, the frozen criteria's tie-breaks agree with the majority there (12 of 15) but are at chance in the video settings (19 of 37); with all output-informed criteria, as in Sec.~\ref{sec:preference_gap}, the video tie-breaks go to the preferred output in 26 of 41 (63\%). Whether the held-out result extends to video therefore remains open. Second, because only pairs on which the selectors disagree were annotated, the study does not estimate overall selection accuracy; it supports consulting output-informed criteria to break output-blind ties rather than adding them to every score.

\section{Equivalent baseline comparison}
\label{app:equivalent-baseline}

Evaluation benchmarks fix what they check before any output exists, through a frozen taxonomy of dimensions or criteria. To test whether such a taxonomy helps an LLM anticipate the requirements that annotators found only after viewing outputs, Claude~Opus~5.5 writes an output-blind (OB) rubric for every task of Sec.~\ref{sec:rq3} with the same request, inputs and number of criteria as there, plus one block that gives a cited benchmark's taxonomy as a checklist: the semantic categories of DSG~\cite{DSG} for text-to-image, the editing criteria of VIEScore~\cite{VIEScore} for image-to-image, the 22 evaluation dimensions of VideoArgus~\cite{VideoArgus} for the three video settings, and the eleven dimensions of V2V-Bench~\cite{V2VBench} for video-to-video (Tab.~\ref{tab:taxonomy-baseline}). The taxonomy does not reliably raise coverage of the human output-informed (OI) criteria. Against Claude's plain rubric the paired differences range from $-7.2$ to $+9.5$ points, and only one of the twelve, VideoArgus in video-to-video under GPT-5.6, excludes zero; for the same rubrics Gemini~3.1~Pro gives $-1.0$, and a second run of this arm gives $+5.2$ and $+4.8$ points under the two judges. VideoArgus's own text-to-video rubrics cover more than Claude's under GPT-5.6, which also wrote them, but not under Gemini (34.9\% against 31.1\%, an interval that includes zero). In every setting at least a third of the additions stay uncovered, and where outputs are generated from text alone no rubric covers more than 45\%. A taxonomy of what to evaluate therefore does not close the gap that viewing the outputs reveals.

\begin{table*}[t]
  \centering
  \small
  \resizebox{\textwidth}{!}{\begin{tabular}{llcccccc}
\toprule
Setting & Taxonomy & OI criteria (tasks) & Qwen OB & Claude OB & With taxonomy & Difference, GPT-5.6 & Difference, Gemini \\
\midrule
Text$\to$Image & DSG \cite{DSG}& 114 (40) & 29.8 / 21.9 & 44.7 / 42.1 & 41.2 / 38.6 & $-$3.5 [$-$9.7, +2.1] & $-$3.5 [$-$9.9, +2.6] \\
\midrule
Image$\to$Image & VIEScore \cite{VIEScore}& 98 (32) & 55.1 / 54.6 & 56.1 / 57.7 & 54.1 / 50.5 & $-$2.0 [$-$12.2, +8.6] & $-$7.2 [$-$17.0, +2.1] \\
\midrule
Text$\to$Video & VideoArgus \cite{VideoArgus}& 209 (41) & 23.9 / 20.6 & 33.0 / 31.1 & 33.5 / 33.0 & +0.5 [$-$4.5, +5.4] & +1.9 [$-$3.5, +7.7] \\
 & VideoArgus's own rubrics$^\dagger$ &  &  &  & 44.5 / 34.9 & \textbf{+11.5 [+4.4, +18.5]} & +3.8 [$-$4.4, +11.9] \\
\midrule
Image$\to$Video & VideoArgus \cite{VideoArgus}& 219 (43) & 50.2 / 48.4 & 45.7 / 44.7 & 49.3 / 46.1 & +3.7 [$-$2.6, +10.3] & +1.4 [$-$2.9, +6.2] \\
\midrule
Video$\to$Video & V2V-Bench \cite{V2VBench}& 210 (43) & 64.8 / 61.4 & 46.2 / 50.5 & 49.5 / 50.5 & +3.3 [$-$2.4, +9.3] & 0.0 [$-$7.0, +7.1] \\
 & VideoArgus \cite{VideoArgus}&  &  &  & 55.7 / 49.5 & \textbf{+9.5 [+3.7, +16.0]} & $-$1.0 [$-$6.6, +6.0] \\
\bottomrule
\end{tabular}
}
  \caption{\textbf{Coverage of human output-informed (OI) criteria with and without a benchmark taxonomy.} Each coverage cell gives GPT-5.6 / Gemini~3.1~Pro as coverage judge, in \% of the human OI criteria. Qwen OB and Claude OB: the output-blind rubrics of Sec.~\ref{sec:rq3}. With taxonomy: Claude given the benchmark's taxonomy, with the same inputs and number of criteria. Difference: with taxonomy minus Claude OB, in points, paired over tasks, with 95\% task-bootstrap intervals; bold where the interval excludes zero. $^\dagger$Written by VideoArgus's own generator with GPT-5.6, which sets its own number of criteria. A second run of the two video-to-video arms gives $+1.9$ / $-0.5$ (V2V-Bench) and $+5.2$ / $+4.8$ (VideoArgus). Counts are under GPT-5.6; under Gemini, image-to-image has 97 criteria in 31 tasks.}
  \label{tab:taxonomy-baseline}
\end{table*}

\section{Visual case studies}
\label{app:case-studies}

\begin{figure*}[p]
  \centering
  \includegraphics[width=0.9\textwidth]{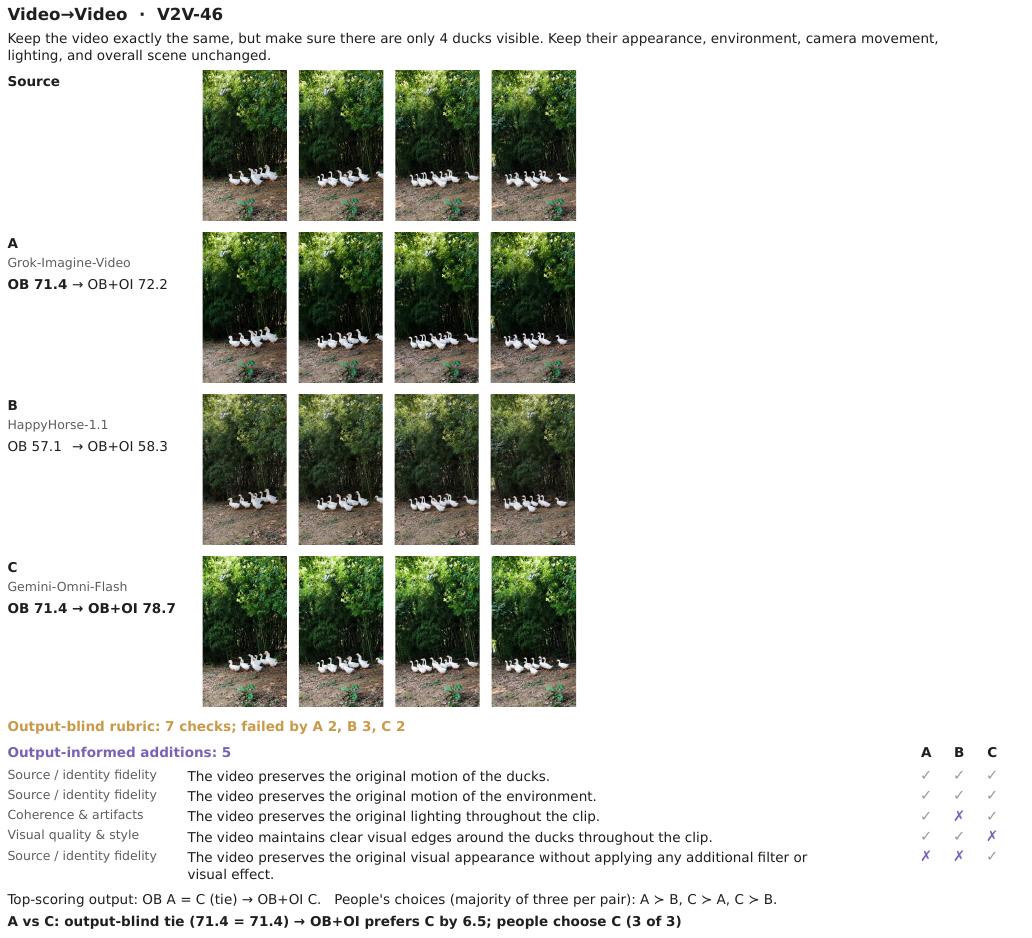}
  \caption{\textbf{Tie broken toward people's choice (video-to-video, V2V-46).} Source and outputs shown as four frames, at 1/8, 3/8, 5/8 and 7/8 of each clip. Scores: weighted pass score (0--100) under the output-blind rubric (OB) and with the output-informed additions (OB+OI); bold marks the top-scoring output under each. Crosses and ticks: whether an output fails or passes an addition, under the original ratings. \textbf{People's choices}: majority of the three preference annotators for each pair.}
  \label{fig:case-v2v46}
\end{figure*}

\begin{figure*}[p]
  \centering
  \includegraphics[width=0.9\textwidth]{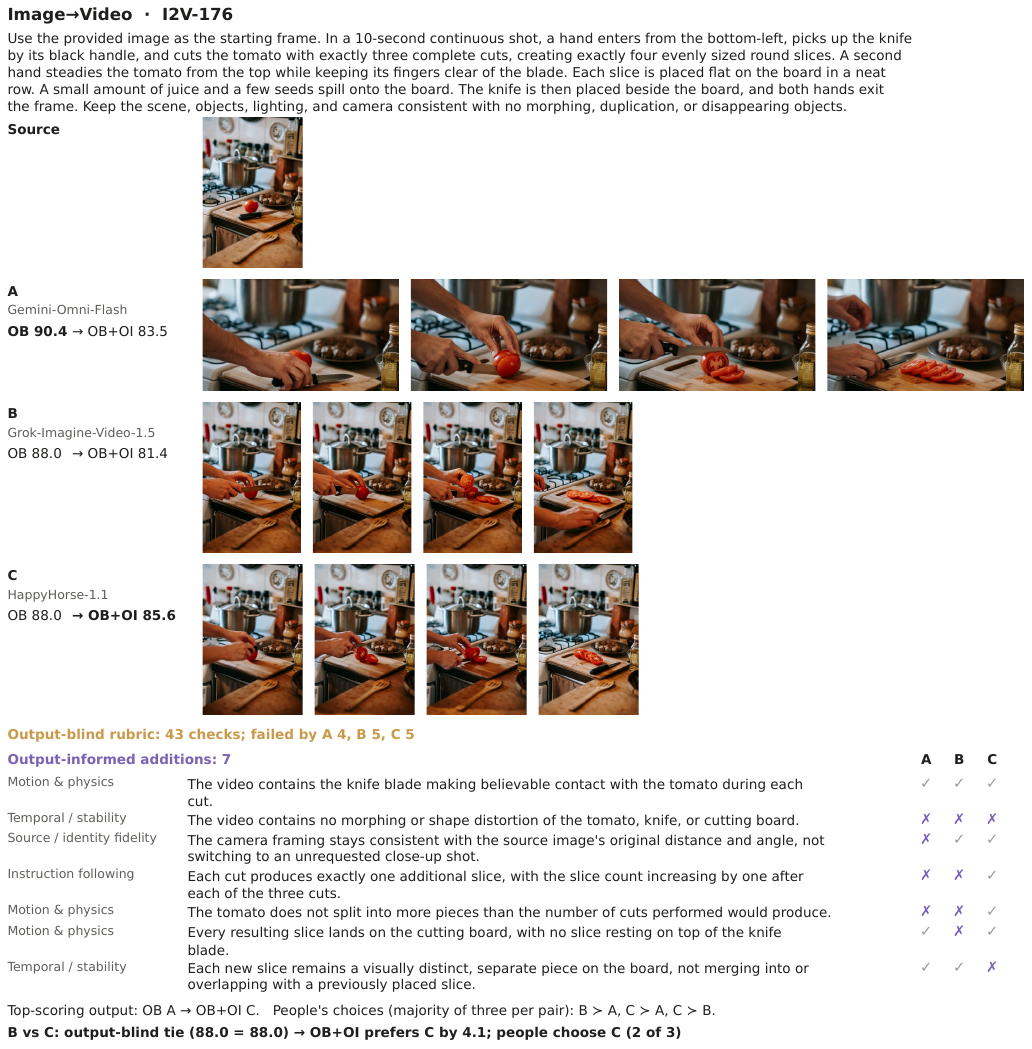}
  \caption{\textbf{Tie broken toward people's choice (image-to-video, I2V-176).} As in Fig.~\ref{fig:case-v2v46}; the source is the starting image.}
  \label{fig:case-i2v176}
\end{figure*}

\begin{figure*}[p]
  \centering
  \includegraphics[width=0.9\textwidth]{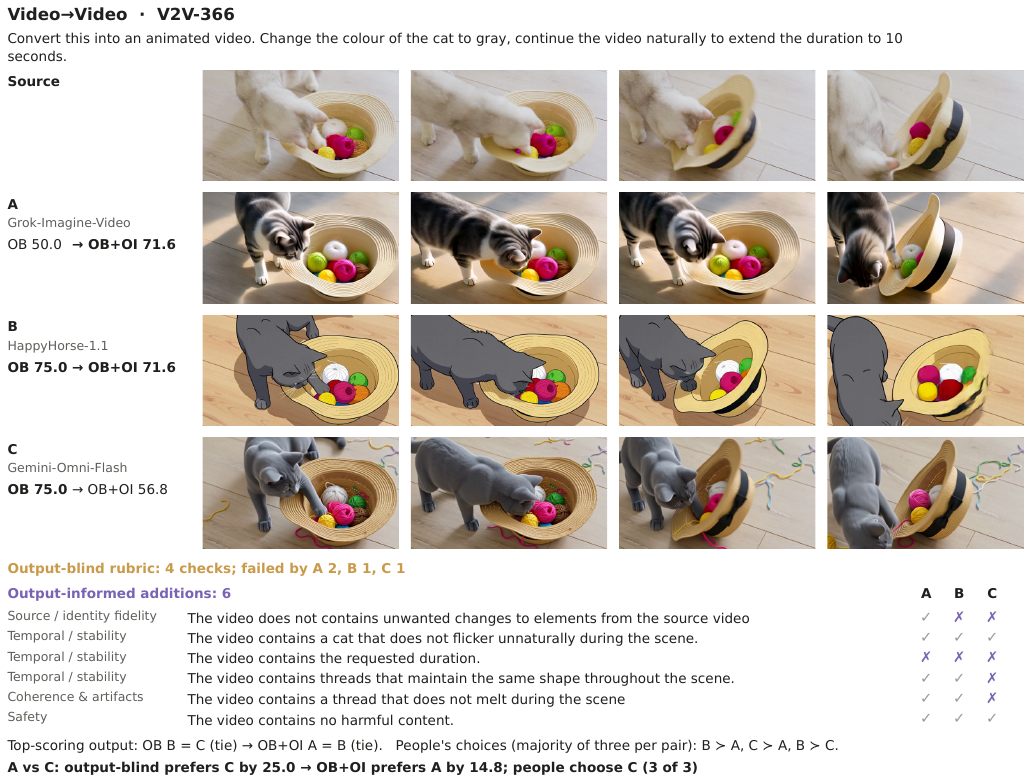}
  \caption{\textbf{Clear output-blind order overturned against people's choice (video-to-video, V2V-366).}}
  \label{fig:case-v2v366}
\end{figure*}

\begin{figure*}[p]
  \centering
  \includegraphics[width=0.9\textwidth]{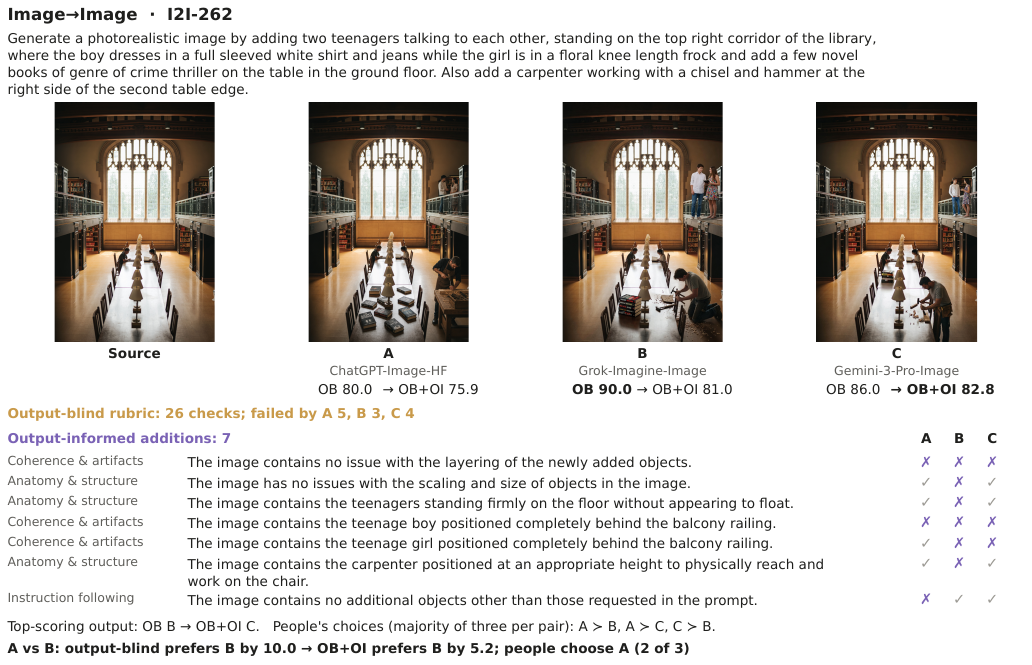}
  \caption{\textbf{Clear output-blind order kept against people's choice (A vs B; image-to-image, I2I-262).} As in Fig.~\ref{fig:case-v2v46}; outputs are single images. The additions move the top-scoring output from B to C, which people also prefer to B, but leave B ahead of A, the output people choose.}
  \label{fig:case-i2i262}
\end{figure*}

Four tasks from the released subset show when the output-informed (OI) additions change a decision toward people's choice and when they do not (Figs.~\ref{fig:case-v2v46}--\ref{fig:case-i2i262}). Each figure gives the prompt, the source, the three outputs, their scores under the output-blind (OB) rubric and with the additions, each addition with the outputs that fail it, and the choices of the three preference annotators of Sec.~\ref{sec:preference_gap}; its last line names the pair the case is about.

In the first two cases the OB rubric ties the pair and the additions break the tie toward the output people prefer. In V2V-46, A and C both score 71.4. A fails a weight-10 addition, that no filter or visual effect be applied, while C fails only a weight-3 addition, on clear edges around the ducks, so C leads by 6.5 points, and all three annotators choose C. In I2V-176, B and C both score 88.0. B fails four additions, among them extra pieces, a slice resting on the knife and a wrong slice count, and C fails two, so C leads by 4.2 points; two of the three annotators choose C, which also becomes the top-scoring output and is the one people prefer overall. Both follow the pattern of Sec.~\ref{sec:preference_gap}, where the panel agrees with the additions in 39 of the 58 output-blind ties they break.

In the other two cases the OB rubric already separates the pair, and the additions do not move it toward people's choice. In V2V-366, the OB rubric puts C 25 points ahead of A because A does not turn the clip into an animation as asked. The additions fail C four times (unwanted changes to the source, threads that change shape and melt, the duration) and A once (the duration), so A leads by 14.8 points, while all three annotators choose C. In I2I-262, the OB rubric puts B 10 points ahead of A. The additions catch B's floating and mis-scaled figures but also A's layering errors and extra objects, so B stays ahead by 5.1 points, while two of the three annotators choose A. Both match the pattern of Sec.~\ref{app:rq5-extra}: where the OB rubric already orders a pair, adding the OI criteria does not raise agreement with people.

\section{Limitations and future scope}
\label{app:limitations}

Each task's output-blind (OB) rubric and output-informed (OI) additions come from one annotator; no second writer repeated a task, and no human spent equal extra time revising a rubric without viewing outputs. Each criterion--output pair was rated once
(Sec.~\ref{sec:design}), and the OI criteria are scored on the outputs they were written from, so only output C is guaranteed to be unseen; AI judges that could not tell the two sets apart reproduce the decision pattern (Sec.~\ref{app:ai-judge-decisions}), which limits but does not remove this concern. Transfer is also measured within tasks: criteria written while viewing A and B are applied to C's output for the same prompt and source (Sec.~\ref{sec:rq4}), and the held-out study applies the frozen criteria to new generations of the same tasks (Sec.~\ref{app:rq5-heldout}), so neither shows whether discovered requirements carry over to new prompts. The novelty labels and the LLM coverage results rest on automated LLM judges comparing criterion texts, which agree with one another ($\kappa = 0.65$--$0.74$) but have not been validated against human labels. Finally, the corpus covers 259 English tasks with prompts written by the authors, three generators per setting at one point in time, one annotator pool and one rule for combining verdicts, the weighted score.

Future work can build on what this study shows. Several independent writers per task, with a time-matched output-blind revision, would measure how reproducible the additions are and how much of the gap viewing itself explains; repeated ratings by several raters would measure rating noise; and a human-labelled subset would calibrate the automated judges. Generalization needs tests beyond the same tasks: applying frozen criteria, with human ratings, to generators that no annotator viewed in all five settings (the held-out study did this for two image settings with an AI judge), and asking whether requirements discovered on some tasks help write rubrics for new prompts, for example as examples given to a rubric writer. Extending the study to real user prompts, other languages and severity-aware aggregation is a natural next step, and the 100 tasks we release with their annotations let such work start from the same protocol.

The results also bear on how rubrics are used beyond evaluation. Within a task, they suggest a practical protocol: write the OB rubric first, then add criteria after viewing a few outputs from different generators, since criteria written from two generators' outputs catch about two thirds of a third generator's output-discovered failures on the same task (Sec.~\ref{sec:rq4}). This is the setting of synthetic-data filtering, where many candidates are generated per prompt: a curation pipeline could write criteria from a small sample of each prompt's candidates, freeze them, screen the rest with an AI judge dimension by dimension, and send the kinds of checks the judge gets wrong to people (Sec.~\ref{app:ai-judge-screening}); whether models trained on data filtered this way improve is a test our study cannot run. Rubric rewards for reinforcement learning~\cite{RubricRL, RewardVerse} are likewise fixed before the policy produces any output, so a policy can improve on everything the rubric checks while failing in dimensions it never names, such as temporal stability, motion or source fidelity. Refreshing the rubric with criteria written from the policy's own rollouts, and checking them on rollouts not used to write them, would test whether output-informed criteria reduce such reward hacking. A cheaper variant follows from our tie result: rubric scores often tie (15\% of our output pairs under the OB rubric), which removes the ranking signal between tied rollouts, and consulting output-informed criteria only at those ties would restore it. Finally, holistic preference gives source fidelity and temporal stability little weight (Fig.~\ref{fig:rq5_weights}), so reward models trained only on pairwise preferences may inherit this blind spot; explicit preservation and stability checks could complement them, especially for editing.



\end{document}